%% file: main.tex
\pdfoutput=1
\documentclass[10pt,twocolumn,letterpaper]{article}
\usepackage{preprint}

\usepackage{bm}
\usepackage{dsfont}
\usepackage{microtype}
\usepackage{multirow,tabularx,array}
\usepackage{colortbl}
\usepackage{pifont}
\usepackage{placeins}
\usepackage{dblfloatfix}
\definecolor{linkblue}{rgb}{0.21,0.49,0.74}
\usepackage[pagebackref,breaklinks,colorlinks,allcolors=linkblue]{hyperref}
\graphicspath{{figures/}}

\renewcommand{\topfraction}{0.95}\renewcommand{\dbltopfraction}{0.95}\renewcommand{\bottomfraction}{0.8}
\renewcommand{\textfraction}{0.05}\renewcommand{\floatpagefraction}{0.9}\renewcommand{\dblfloatpagefraction}{0.9}
\newcommand{\para}[1]{\paragraph{#1}}
\newcommand{\Yh}{\hat Y}
\newcommand{\sg}{\mathrm{sg}}
\newcommand{\x}{$\times$}

\title{Grid2Lane: Cells Estimate Geometry, Queries Decide Lanes\\for Monocular 3D Lane Detection}
\author{
Xiang Jia$^{1}$ \quad
Zhicheng Xu$^{1}$ \quad
Jiangdong Xia$^{1}$ \quad
Aizierjiang Aiersilan$^{2}$\\[4pt]
$^{1}$Independent Researcher \qquad $^{2}$George Washington University\\
{\tt\small lovelyday2016@foxmail.com \quad littlemonsterserse@gmail.com}\\
{\tt\small kennyxjd@foxmail.com \quad alexandera@gwu.edu}
}

\begin{document}
\maketitle

\input{sec/0_abstract}
\input{sec/1_intro}
\input{sec/2_related}
\input{sec/3_method}
\input{sec/4_exp}
\input{sec/5_conclusion}

\section*{LLM Usage Statement}
Claude Fable 5.1 (Anthropic) was used to assist with exploring related work in the initial phase of drafting, polishing the text and wording, checking grammar in the later phase, formatting the LaTeX manuscript, and minor code support. The research ideas, the method, and all claims and conclusions are the authors' own, and the authors take full responsibility for the content of the paper.

{
    \small
    \bibliographystyle{ieeenat_fullname}
    \bibliography{main}
}

\FloatBarrier
\setcounter{section}{0}
\setcounter{table}{0}
\setcounter{figure}{0}
\setcounter{equation}{0}
\renewcommand{\thesection}{\Alph{section}}
\renewcommand{\thetable}{S\arabic{table}}
\renewcommand{\thefigure}{S\arabic{figure}}
\renewcommand{\theequation}{S\arabic{equation}}
\renewcommand{\theHsection}{S\Alph{section}}
\renewcommand{\theHtable}{S\arabic{table}}
\renewcommand{\theHfigure}{S\arabic{figure}}
\renewcommand{\theHequation}{S\arabic{equation}}
\makeatletter
\setlength{\@fptop}{0pt}\setlength{\@dblfptop}{0pt}
\def\preprintsection{\@startsection {section}{1}{\z@}{-10pt plus -2pt minus -2pt}{7pt}{\large\bf\raggedright}}
\makeatother
\renewcommand{\topfraction}{0.95}\renewcommand{\dbltopfraction}{0.85}\renewcommand{\bottomfraction}{0.85}
\renewcommand{\textfraction}{0.05}\renewcommand{\floatpagefraction}{0.85}\renewcommand{\dblfloatpagefraction}{0.85}
\setcounter{topnumber}{4}\setcounter{dbltopnumber}{4}\setcounter{bottomnumber}{2}\setcounter{totalnumber}{6}

\maketitlesupplementary

\noindent\textbf{Contents.} Each section expands the section of the paper named in its title. Tables, figures and equations are numbered S1, S2, \dots, and numbers without S refer to the
paper.
\begin{itemize}[nosep,leftmargin=1.6em]
\item[\ref{supp:related}] Where geometry and instances come from (Sec.~2): \cref{tab:s3a}.
\item[\ref{supp:group}] Grouping head, membership target and decoding (Secs.~3.3--3.5).
\item[\ref{supp:dense}] Dense baseline and road-profile prior (Sec.~3.2): \cref{fig:s11,tab:s11b}.
\item[\ref{supp:train}] Data, training, evaluation, reproductions and extended results (Secs.~4.1--4.2): \cref{tab:s8,tab:s6,tab:s6b}.
\item[\ref{supp:error}] Where lane assembly goes wrong (Sec.~4.3): \cref{tab:s2c}.
\item[\ref{supp:assembly}] Per-lane decisions on the same dense output (Sec.~4.3): \cref{tab:s2b}.
\item[\ref{supp:ablation}] Geometry source and design ablation (Sec.~4.4): \cref{tab:s2a,fig:s3d}.
\item[\ref{supp:deploy}] Efficiency and deployment (Sec.~4.5): \cref{tab:s9b}, \mbox{Figs.~S3--S8}.
\item[\ref{supp:apollo}] Apollo 3D Synthetic (Sec.~4.5): \cref{tab:s10}.
\end{itemize}

\input{supp/n01_related}
\input{supp/n04_group}
\input{supp/n03_dense}
\input{supp/n05_train}
\input{supp/n02_error}
\input{supp/n07_assembly}
\input{supp/n08_ablation}
\input{supp/n10_deploy}
\input{supp/n11_apollo}
\FloatBarrier

\end{document}

%% file: sec/0_abstract.tex
\begin{abstract}
Monocular 3D lane detection must deliver whole lanes in real time on the embedded processor of a car. Dense methods estimate the lateral position and height of a lane from the local evidence in each cell of the BEV grid, but they form lanes after the network by clustering or graph search, in which score thresholds decide whether a group of cells is a
lane and where the lane ends. We find that 84\,\% of the false positives of
clustering on a strong dense baseline are errors in these two per-lane decisions. We therefore propose Grid2Lane (G2L), which retains the per-cell geometry in a dense head and assigns the per-lane decisions to a fixed set of queries. The dense head predicts objectness, lateral position
and height for each cell over a road-profile prior that maintains IPM alignment on slopes. Each query predicts a membership for each cell, is matched one-to-one to a ground-truth lane and is supervised on the whole lane. Decoding applies two thresholds and takes a membership-weighted average of the dense geometry, so that the detector and its decoding form one static graph. On identical dense outputs, G2L improves the whole precision--recall curve over clustering, row linking and learned
adjacency with graph search. Its precision at equal recall is 3.7 points higher than that of clustering. When the queries of G2L replace the clustering in BEV-LaneDet without any other architectural change, F1 improves by 1.4. On OpenLane, G2L achieves the highest F1 with all three backbones. With ResNet-18, it reaches 67.5 F1, outperforming every published method with a ResNet backbone, including those that use LiDAR, multiple frames or map priors. With ResNet-50 and a frozen DINOv3 ViT-B, it reaches 68.3 and 69.1, respectively, outperforming all published methods. G2L-S
runs in 12.1\,ms on a Jetson Orin Nano Super, and its latency grows by 0.3\,ms from zero to more than ten lanes.
\end{abstract}

%% file: sec/1_intro.tex
\section{Introduction}
\label{sec:intro}

A camera-based driving system needs the 3D lanes ahead of the vehicle as whole polylines in every frame, computed on an embedded processor, and the extent of each lane matters as much as its position. Two families of detectors deliver them. Per-instance methods
predict each lane from its own query or anchor~\cite{persformer,latr,anchor3dlane}, which makes the lane the unit of training and lets each instance carry its own geometry. Dense
bird's-eye-view (BEV) methods~\cite{bevlanedet,glane3d,hsdflane} predict objectness, lateral position and height for each cell of a BEV grid under instance-agnostic supervision that exploits local cues, but form the lanes after the network, either by embedding clustering~\cite{lanenet,bevlanedet,heightlane,sclane,depth3dlane,hsdflane}
or by Dijkstra over learned keypoint adjacency~\cite{glane3d}.

\input{tables/fig_teaser}

The two families differ in how they assign the two kinds of quantities that describe a lane. Where a lane lies on a row, that is, its lateral position and height, is \emph{per-cell geometry} and is determined by local evidence. Whether a group of cells forms a lane, and on which
row the lane ends, are \emph{per-lane decisions}, which no single cell can make. The evaluation also scores them per
lane: a prediction that extends more than a third beyond the end of its ground-truth lane is a false positive, and one
that stops more than a quarter short is a miss~\cite{genlanenet,persformer}. Per-instance methods assign both quantities to the queries, whereas dense methods assign both to the cells and score thresholds. Since dense methods have no loss that compares a predicted lane with an annotated one as a whole, clustered lanes may extend beyond the end of the ground truth or appear where no lane is annotated (\cref{fig:teaser}, left). On our strong dense baseline, 84\,\% of the false positives
of clustering are of these two kinds (\cref{fig:observation}b), and raising the score threshold of clustering removes them only together with
weak lanes, along one precision--recall curve (\cref{fig:observation}a).

\input{tables/fig_observation}

We therefore propose Grid2Lane (G2L), which assigns each kind of quantity its own estimator (\cref{fig:overview}). A dense head estimates the per-cell
geometry over a road-profile prior, a chain of vertical curves regressed from the image that preserves the alignment of inverse perspective mapping (IPM) sampling on slopes. A fixed set of queries makes the per-lane decisions over the cells of that head. Each query predicts whether each cell belongs to its lane, is matched to one ground-truth lane and is supervised
on the whole lane. As a result, an over-extended or a spurious lane is penalised directly. The membership target of a cell is set
by the position the cell predicts, graded by its distance to the lane and assigned to the nearest lane only, so that
training and decoding use the same positions. Decoding applies one threshold on existence and one on membership, and takes a membership-weighted average of the dense positions. Since all tensor shapes are fixed, the detector and its decoding form one static graph without NMS, clustering or graph search.

Our contributions are:
\begin{enumerate}\setlength{\itemsep}{1pt}\setlength{\parskip}{0pt}\setlength{\topsep}{2pt}
\item \textbf{Grid2Lane}, a monocular 3D lane detector in which a dense head estimates the per-cell geometry and a set of queries makes the per-lane decisions (\cref{sec:method}).
\item \textbf{Controlled evidence that dense detectors lack the per-lane decisions.} On identical dense outputs, clustering, row linking and learned adjacency remain on or below one precision--recall curve, and 84\,\% of the false positives of clustering are over-extended or spurious lanes. Whole-lane supervision lifts the entire curve, with 3.7 points higher precision at equal recall, and 2.4 points higher when the dense layers are frozen (\cref{sec:assembly}).
\item \textbf{Highest F1 on OpenLane with ResNet-18, ResNet-50 and DINOv3~\cite{dinov3}.} G2L achieves a higher F1 than every published ResNet method with ResNet-18 and than all published methods with the two larger backbones. It runs in real time on an embedded GPU with decoding inside the network, timed on the same device as 11 models of 7 other methods (\cref{fig:teaser}, right; Tab.~S9), and its queries replace the clustering in BEV-LaneDet (\cref{sec:exp}).
\end{enumerate}
Code and weights will be released.

%% file: tables/fig_teaser.tex
\begin{figure*}[t]
\centering
\includegraphics[height=1.95in]{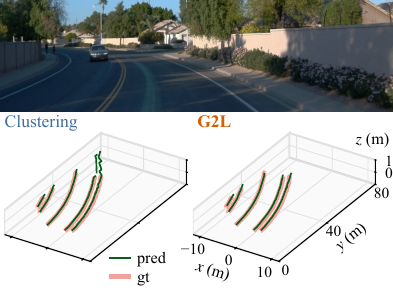}\hfill
\includegraphics[height=1.95in]{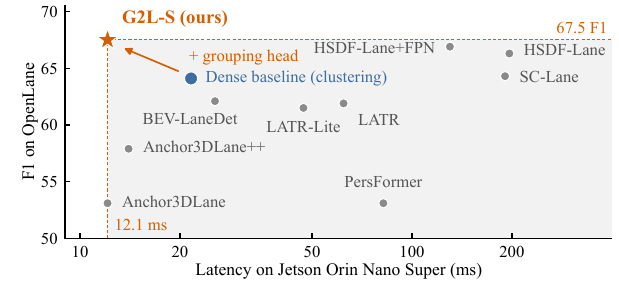}
\vspace{-2mm}
\caption{\textbf{G2L-S is the fastest timed method above 60 F1, and the gain comes from the per-lane decisions.}
\emph{Left:} the same dense output decoded by embedding clustering and by G2L, in 3D below the input image (OpenLane
val; $x$ lateral, $y$ forward, $z$ up; ground truth in red, predicted lanes in green). Clustering extends a lane 20\,m beyond the end of its ground truth and adds a 15\,m lane where there is none; every lane of G2L ends within 4\,m of
the end of its ground truth. \emph{Right:} F1 versus median latency
on a Jetson Orin Nano Super (Tab.~S9); the arrow joins the dense baseline (G2L-S without the grouping head, trained
and decoded with clustering) to G2L-S.}
\label{fig:teaser}
\end{figure*}

%% file: tables/fig_observation.tex
\begin{figure}[t]
\centering
\includegraphics[width=\linewidth]{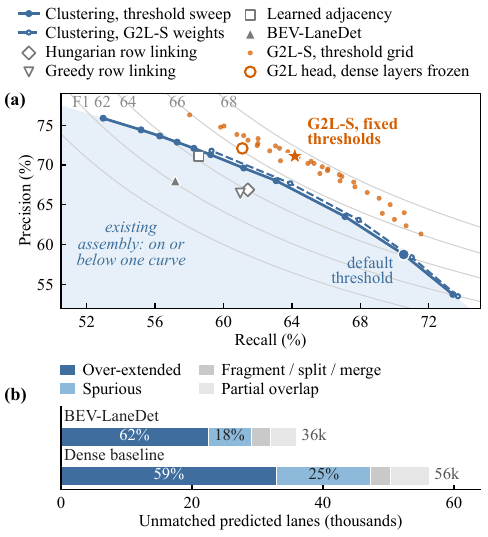}
\vspace{-2mm}
\caption{\textbf{Lane assembly on the dense output} (OpenLane val). (a) Sweeping the score threshold of clustering on the dense baseline yields one precision--recall curve, and the sweep on the G2L-S weights (dashed) follows it. The other assembly schemes and BEV-LaneDet lie on or below this curve, whereas the threshold grid of G2L-S and the G2L head trained on the frozen dense baseline lie above it. (b) Unmatched predicted lanes
by type (Tab.~S6): over-extended and spurious lanes make up about 80\,\% (BEV-LaneDet) and 84\,\% (dense baseline).}
\label{fig:observation}
\end{figure}

%% file: sec/2_related.tex
\section{Related Work}
\label{sec:related}

\para{Monocular 3D lane detection.} 3D-LaneNet~\cite{3dlanenet} and Gen-LaneNet~\cite{genlanenet} established anchor-based detection in an IPM
top view, and PersFormer~\cite{persformer} released OpenLane. HeightLane~\cite{heightlane}, SC-Lane~\cite{sclane}
and HSDF-Lane~\cite{hsdflane} train with LiDAR height maps, Depth3DLane~\cite{depth3dlane} distils a monocular depth
foundation model, SparseLaneSTP~\cite{sparselanestp} uses past frames and SGC-Lane~\cite{sgclane} a standard-definition map. G2L uses only single images and lane annotations. Its dense head models the road as one
continuous surface supervised by lane annotations alone, instead of regressed or mixed ground
planes~\cite{latr,lanecpp,dynaplane} or LiDAR-supervised height maps~\cite{hsdflane,heightlane,sclane}.
ReManNet~\cite{remannet} assumes a smooth road manifold and exploits it through geometric descriptors of the lanes, whereas G2L regresses the surface itself and performs IPM sampling on it.

\input{tables/tab_taxonomy}

\para{Where geometry and instances come from.} Per-instance methods typically regress the geometry of each lane from a query or
a 3D anchor~\cite{persformer,latr,curveformerpp,topobda,anchor3dlane,anchor3dlanepp,pvalane,remannet} and obtain the
instances from the queries or by NMS. GroupLane~\cite{grouplane} outputs a fixed number of instances with one-to-one
matching, each predicting its own geometry. Dense BEV methods predict the geometry per cell and obtain the instances
by post-processing, either embedding clustering~\cite{3dlanenetplus,bevlanedet,heightlane,sclane,depth3dlane,hsdflane} or the directed keypoint adjacency of GLane3D~\cite{glane3d}, extracted with Dijkstra. Rethinking Lanes and
Points~\cite{rethinking} repairs the truncated end points of sparse representations, an error that reduces recall. G2L instead addresses, in the loss, the opposite error of dense assembly: lanes that extend beyond the end of the ground truth and reduce precision.
\Cref{tab:taxonomy} arranges these methods by where their geometry and instances come from, and Supp.~A extends this classification to 2D lane detection, online map construction and keypoint grouping.

\para{Set prediction and mask classification.} DETR~\cite{detr} realises set prediction through Hungarian matching, which removes the need for NMS or Learning NMS~\cite{learningnms} to suppress duplicates. Dense detectors likewise drop NMS through one-to-one
assignment~\cite{defcn,yolov10}, and RT-DETR~\cite{rtdetr} achieves real-time set prediction. In panoptic
segmentation, mask classification~\cite{maskformer,maxdeeplab,mask2former} replaced bottom-up
clustering~\cite{panopticdeeplab}, while SOLO~\cite{solo} assigns instances by location and associative embedding~\cite{associativeembedding} learns tags for grouping. TopoMask~\cite{topomask,topomaskv2,topomaskv3} extracts each centreline from a query mask over the BEV raster, takes the geometry from the mask and from the decoder's own offset and height heads, and fits polynomials after the network. In contrast, the queries of G2L decide membership and existence but not geometry, which is provided by an instance-agnostic dense head, and decoding is a fixed-shape tensor operation. Dynamic label assignment~\cite{ota,tood,yolox} selects the positives of a head from its own predictions, whereas our membership target supervises the queries with the positions predicted by the dense head.

%% file: tables/tab_taxonomy.tex
\begin{table}[t]
\centering\footnotesize
\setlength{\tabcolsep}{4pt}
\renewcommand{\arraystretch}{1.1}
\renewcommand{\tabularxcolumn}[1]{m{#1}}
\caption{\textbf{Where geometry and instances come from.} Post-processing: NMS, clustering or graph search. Set prediction: one-to-one matching with a per-lane loss. Details per method in Supp.~A.}
\label{tab:taxonomy}
\begin{tabularx}{\linewidth}{@{}l>{\hsize=0.84\hsize\raggedright\arraybackslash}X>{\hsize=1.16\hsize\raggedright\arraybackslash}X}
\toprule
 & \multicolumn{2}{c}{Instances from} \\
\cmidrule(l){2-3}
Geometry & post-processing & set prediction \\
\midrule
per instance & Anchor3DLane~\cite{anchor3dlane}, PersFormer~\cite{persformer} & LATR~\cite{latr}, GroupLane~\cite{grouplane}, TopoMask~\cite{topomask} \\
per cell & BEV-LaneDet~\cite{bevlanedet}, GLane3D~\cite{glane3d} & \cellcolor{gray!12}\textbf{G2L} \\
\bottomrule
\end{tabularx}
\end{table}

%% file: sec/3_method.tex
\section{Grid2Lane}
\label{sec:method}

G2L consists of two estimators (\cref{fig:overview}): a dense head for the per-cell geometry (\cref{sec:dense}) and a grouping head for the per-lane decisions (\cref{sec:head,sec:target}), whose outputs are combined by decoding (\cref{sec:decode}).

\input{tables/fig_overview}

\subsection{Output and notation}
\label{sec:overview}

The BEV grid has $R$ rows at fixed longitudinal positions $X_r$ and $C$ columns at lateral positions $Y_c$. For each cell $(r,c)$, the dense head outputs an objectness $o_{rc}$, a lateral position $\Yh_{rc}$ and a height
$\hat Z_{rc}$, all instance-agnostic, together with a BEV feature $\mathbf F_{rc}$. The grouping head predicts $Q$
candidate lanes. Candidate $q$ has an existence score $\hat o_q$, a category and a membership $m_{q,rc}$ for each cell, that is, a soft mask over the grid, and is matched one-to-one to a ground-truth lane or to ``no object''. The existence score decides whether the
candidate is a lane, the membership decides which cells it covers and therefore on which row it ends, and its
position on row $r$ is the weighted average of the dense predictions of its member cells (\cref{eq:decode}). The
network outputs $Q$ lanes \x\ $R$ rows \x\ (lateral position, height, validity), a tensor of fixed shape.

\subsection{Dense geometry estimator}
\label{sec:dense}

The image passes through a backbone and a PAN~\cite{panet} neck, and each of the four feature levels is sampled onto the
BEV grid by IPM. The concatenated result is fed through a U-shaped BEV trunk into a row-wise head with $R{=}90$
rows and $C{=}48$ columns (3--100\,m, $\pm$12\,m). Representing each lane as a function of forward distance holds for 99.9\,\% of ground-truth lanes extending at least 10\,m (Supp.~C). Each cell outputs objectness, category and discrete
distributions of the lateral offset and of the height residual~\cite{gfl}. Cells within the lateral tolerance $d(r)$
of a ground-truth lane (1/1.5/2\,m by distance) are positives. For IPM, each BEV cell is placed on the surface of the road-profile prior instead of the ground plane and projected into the image with the camera parameters, where its feature is sampled. An auxiliary embedding branch is retained in training so that the same network can also be decoded by embedding clustering (\cref{sec:assembly}). Its output is further included in the tokens of the grouping head (Supp.~B). The architecture trained without the
grouping head and decoded by clustering is the \emph{dense baseline} of our controls (Supp.~C).

\para{Road-profile prior (RPP).} Flat-ground IPM samples misaligned features on slopes~\cite{genlanenet}, since the image offset of a road
point from its flat-ground position is $f_v\psi$ for a grade $\psi$, about 20 pixels at 2\,\%. For a lane 3.75\,m to the side, the lateral error
this offset induces at 20--30\,m is of the order of the 1.5\,m matching threshold of the evaluation (Supp.~C). We therefore introduce a physical prior based on the vertical-profile model of road design~\cite{aashto}, namely a chain of parabolic vertical curves with a cross slope,
\begin{equation}
S(X,Y)=\int_0^X g(t)\,\mathrm dt+e(X)\,Y,
\label{eq:rpp}
\end{equation}
where the grade $g$ and the cross slope $e$ are interpolated linearly between their values at $X=0$, 30, 60 and 100\,m, so that the profile is parabolic on each segment. These node values are regressed per frame from the image and supervised by lane annotations alone. The
surface is both the IPM sampling surface and the height prior of the dense head. In training, a differentiable least-squares layer~\cite{vangansbeke,optnet,ddn} refits its parameters to the predicted heights. Fitted to the ground truth, the surface lies within 10\,cm of 94.5\,\% of the lane points on frames with an uphill or downhill slope of at least 2\,\%, compared with 36.5\,\% for a constant-grade plane. RPP cuts the mean fitting error from 8.1\,cm to 3.6\,cm (Tab.~S2); the $8\times8$ refit acts only in the training road loss, while inference uses the regressed surface directly.

\subsection{Grouping head}
\label{sec:head}

The grouping head decodes $Q$ queries with masked attention and per-layer Hungarian matching~\cite{mask2former}. We set $Q{=}24$ since OpenLane annotates at most 24 lanes per frame~\cite{persformer}. Since a lane is a thin curve that occupies one or two cells per row, we design the input of the decoder, the granularity of membership and the membership target (\cref{sec:target}) accordingly.

\para{Token adapter.} We introduce a token adapter that partitions the $90\times48$ grid into 720 patches of $3\times2$ cells (rows \x\ columns) and packs each patch into one token regardless of its score, which keeps the number of tokens fixed. A token contains the dense-head outputs within the patch, with stop-gradient on the geometric ones, and the mean BEV feature of the patch. The tokens are
encoded by two self-attention layers and shared by all decoder layers.

\para{Per-cell membership.} A patch can span two lanes, and in the far range its three rows span 6\,m. Membership is therefore predicted per cell, while attention remains on the 720 tokens. With $\mathbf e_k$ the mask feature of
token $k$, $k(r,c)$ the token of cell $(r,c)$, $\mathbf u_q$ the mask vector of query $q$ and $W$, $\mathbf b$ a linear
map shared by all queries, the membership logit is
\begin{equation}
m_{q,rc}=\mathbf u_q^{\top}\big(W\mathbf F_{rc}+\mathbf b+\mathbf e_{k(r,c)}\big).
\label{eq:cellmask}
\end{equation}
The token-level mask for masked attention is the maximum over the six cells of a token.

\subsection{Membership target}
\label{sec:target}

We propose a membership target that is set by the position the cell predicts (\cref{fig:overview}). For cell $(r,c)$ and ground-truth lane $l$, it is
\begin{equation}
\begin{aligned}
m^{*}_{l,rc}&=\mathds{1}\big[\,l=\arg\min\nolimits_{l'\in\mathcal L_r}\hat\delta_{l'rc}\big]\cdot
\operatorname{clip}\!\Big(1-\frac{\hat\delta_{lrc}}{d(r)},\,0,\,1\Big),\\
\hat\delta_{lrc}&=\big|\sg(\Yh_{rc})-Y^{*}_{lr}\big|,
\end{aligned}
\label{eq:target}
\end{equation}
where $Y^{*}_{lr}$ is the lateral position of lane $l$ on row $r$, $\mathcal L_r$ the lanes annotated on row $r$ and
$\sg(\cdot)$ stop-gradient. A cell is thus a member only if its predicted position lies within the tolerance, which makes the target consistent with the decoding. Since a weighted average is a convex combination, if all members of a lane on a
row lie within the tolerance, the decoded position does too. The target is graded like the weights of \cref{eq:decode}. A cell within the tolerance of several lanes is assigned to the nearest one, as each cell is assigned to a single query at inference.

\subsection{Matching, losses and decoding}
\label{sec:decode}

\para{Matching and losses.} The matching cost between query $q$ and ground-truth lane $l$ has four terms: the existence
score of $q$, the probability of the category of $l$, and the BCE and Dice between the membership of $q$ and the cell mask of $l$.
After matching, the loss uses the same four terms. The membership of each matched query is supervised on all cells by BCE and Dice against the target of \cref{eq:target} for its lane. Its existence score is supervised with the Dice
between the predicted and ground-truth masks as the target, as in quality-based targets~\cite{gfl,varifocalnet,maskscoring}, and its category by cross-entropy, while unmatched queries learn ``no object''. As a result, an over-extended mask and a spurious query are penalised directly, whereas an embedding loss penalises neither. The losses apply to the initial queries
and to each decoder layer. The grouping head is trained jointly with the dense head (schedule and weights in
Supp.~B and D).

\para{Decoding.} Each of the two per-lane decisions has its own threshold. Queries with $\sigma(\hat o_q)\ge\theta_e$ are retained and form the set $\mathcal Q$. Each cell is assigned to the query in $\mathcal Q$ that maximises $\sigma(m_{q,rc})\,\sigma(\hat o_q)$,
provided its membership probability is at least $\theta_m$, which determines where each lane ends. With $\mathcal M_q$ the
cells of query $q$, its lateral position on row $r$ is
\begin{equation}
\bar Y_{qr}=\frac{\sum_{c:(r,c)\in\mathcal M_q}w_{q,rc}\,\Yh_{rc}}{\sum_{c:(r,c)\in\mathcal M_q}w_{q,rc}},\quad
w_{q,rc}=\sigma(m_{q,rc})\,\sigma(o_{rc}),
\label{eq:decode}
\end{equation}
and $\bar Z_{qr}$ likewise. Lanes covering fewer than four rows are discarded. Decoding is a fixed-shape tensor
operation without NMS, clustering or graph search, and is exported with the network as one static graph.

%% file: tables/fig_overview.tex
\begin{figure*}[t]
\centering
\includegraphics[width=\linewidth]{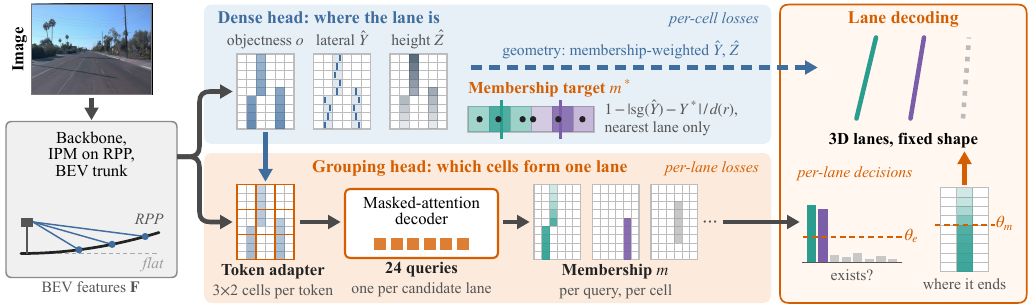}
\vspace{-1.5mm}
\caption{\textbf{Overview of G2L.} The dense head (blue) predicts the per-cell geometry with per-cell losses. The grouping head (orange) makes the per-lane decisions, i.e.\ which cells form one lane: 24 queries attend to tokens of $3\times2$ cells and
predict a membership for each cell, supervised per lane with the target of \cref{eq:target}. Decoding retains the queries whose existence score reaches
$\theta_e$ and, for each, the cells whose membership is at least $\theta_m$ (a lane ends at its last member row), and takes the position from the dense head
(\cref{eq:decode}).}
\label{fig:overview}
\end{figure*}

%% file: sec/4_exp.tex
\section{Experiments}
\label{sec:exp}

\subsection{Setup}
\label{sec:setup}

\input{tables/tab_main}

\para{Data and evaluation.} We use OpenLane-1000~\cite{persformer} (annotation v1.2) and the official evaluation code on the validation set (matching threshold 1.5\,m), and additionally report F1 under the strict 0.5\,m threshold. OpenLane has 157,807 training and 39,981 validation frames (140,193 evaluated lanes).
On Apollo 3D Synthetic~\cite{genlanenet}, we use the official splits. For zero-shot evaluation, weights trained on
OpenLane are evaluated on the Balanced test set without any adaptation.

\para{Implementation.} The input is 600\x800. G2L-S uses ResNet-18, G2L-B ResNet-50~\cite{resnet} with a wider
neck and BEV trunk, and G2L-D replaces the backbone of G2L-B with a frozen DINOv3~\cite{dinov3} ViT-B/16~\cite{vit} (34.1\,M trainable parameters). All
G2L models on OpenLane are trained for 16 epochs, and we evaluate the EMA weights of the last epoch using the same fixed thresholds across models, $\theta_e{=}0.4$ and $\theta_m{=}0.8$ (details and the timing protocol in Supp.~B--F and H; Apollo in
Supp.~I). Our reproductions of
BEV-LaneDet~\cite{bevlanedet}, whose code and weights are no longer public, and of GLane3D-Lite~\cite{glane3d},
whose code has not been released, match or exceed the reported results (GLane3D-Lite: 62.3 vs.\ 61.5 F1; Tab.~S3).

\subsection{Comparison with the state of the art}
\label{sec:main}

G2L has the highest F1 with all three backbones (\cref{tab:main}). G2L-S with ResNet-18 reaches 67.5, and 64.7 at 360\x480, the input size of ReManNet, which reaches 63.5 with the same backbone. G2L-S also outperforms GLane3D-Large with Swin-B~\cite{swin}. It outperforms every method with a ResNet backbone, including those with LiDAR
supervision, LiDAR input (DV-3DLane-Large~\cite{dv3dlane}, 66.8), multiple input frames or an SD-map prior
(SGC-Lane~\cite{sgclane} with ResNet-50, 65.6; Tab.~S4). The only published method with a higher F1 than G2L-S is SGC-Lane with a Swin-B backbone and an SD-map prior at inference (68.0). G2L-B reaches 68.3 and G2L-D reaches 69.1, both outperforming this method. G2L-B is 1.4 higher than the best ResNet-50 method (HSDF-Lane + FPN~\cite{hsdflane}, 66.9), which is trained with LiDAR height maps. Under the strict 0.5\,m
threshold, G2L-B and G2L-D exceed GLane3D-Large with Swin-B, and G2L-S exceeds the ResNet-50 GLane3D-Base by 2.8. G2L-S achieves the lowest lateral errors among the camera-only ResNet-18/34 methods (Tab.~S4). On curves and merge \& split, all three G2L models outperform the compared methods (Tab.~S5): even G2L-S (ResNet-18) leads all of them on both (75.1 vs.\ 74.2 and 69.2 vs.\ 67.7), while G2L-D reaches 77.9 and 71.4.

\subsection{Per-lane decisions on the same dense output}
\label{sec:assembly}

\input{tables/tab_assembly}

We isolate the per-lane decisions with three controls. First, the same G2L-S weights are decoded by each assembly scheme, so that the dense outputs are identical. Second, the dense baseline (\cref{sec:dense}) is frozen and only an assembly module is trained, so that joint training cannot change the dense outputs. Third, the grouping head replaces the clustering in our reproduction of BEV-LaneDet~\cite{bevlanedet}, a second dense detector.

\para{Existing assembly schemes.} With embedding clustering, the dense baseline recalls 70.5\,\% of the lanes, whereas BEV-LaneDet recalls 57.2\,\%; at the recall of BEV-LaneDet, the precision of the dense baseline is 72.9 versus 68.0. Raising the clustering score threshold trades this recall for precision along one
curve (\cref{fig:observation}a), on which F1 peaks at 65.5. Greedy and Hungarian row linking using grid-searched parameters reach 63.6 and 64.0 on the dense baseline (Tab.~S7). When trained jointly on the dense-baseline architecture, learned adjacency with Dijkstra as in GLane3D~\cite{glane3d} reaches 64.2. All of them lie on or below the clustering curve.

\para{Types of false positives.} We classify the unmatched predicted lanes (false positives) using the two thresholds of the official evaluation (\cref{fig:observation}b, Tab.~S6). On the dense baseline, 59\,\% are over-extended lanes, which cover a ground-truth lane but extend beyond its end, as clustering may link distant low-score cells
along with the rest. Another 25\,\% are spurious lanes with no ground truth nearby. Fragments, splits and merges, the
errors of putting cells into the wrong lane, account for 5\,\%, and the remaining 11\,\% partially overlap a
ground-truth lane. BEV-LaneDet has a similar composition (62, 18 and 8\,\%). The embedding loss is defined only on the cells of ground-truth lanes and thus does not account for extent and existence, while the objectness loss penalises cells beyond
the end one at a time. Clustering decodes the cells above one score threshold, which decides both extent and existence. Raising this threshold removes over-extended parts only with weak lanes and thus traces \cref{fig:observation}a.

\para{G2L improves the whole curve.} With the same G2L-S weights (\cref{tab:assembly}), G2L with fixed thresholds reaches 67.5, which is 3.5 higher than default clustering, 1.7 higher than clustering tuned on the validation set, and also higher than both row linkers. Over $\theta_e\in[0.2,0.7]$ and $\theta_m\in[0.5,0.9]$, it exceeds tuned clustering at each setting and reaches 67.8 at the best one. Compared with the clustering sweep of the same weights (Supp.~F), G2L achieves 3.7 points higher precision at equal recall and 4.1 points higher recall at equal precision. Its whole threshold grid lies above the clustering curve of the dense baseline
(\cref{fig:observation}a). When decoded by clustering, the G2L-S weights are within 0.2 F1 of the dense baseline trained only for clustering, which shows that the gain comes from the per-lane decisions. The margin over default clustering increases from 3.5 to 4.4 at 0.5\,m.

\para{Frozen dense layers.} With the dense baseline frozen, the dense outputs are bit-identical. The G2L grouping head reaches 66.1 and achieves 2.4 points higher precision than clustering at equal recall (\cref{fig:observation}a), while the jointly trained G2L-S reaches 67.5. Learned adjacency with graph search is trained on the connections between keypoints and, like clustering, has no loss on the whole lane. Even with duplicate removal and 0.5 score filtering (+0.1 and +0.5 F1), this strengthened GLane3D control reaches 64.0 F1 when frozen (below the clustering curve) and 64.2 F1 jointly (58.6 vs.\ 64.2 recall at 71.1 precision).

\para{Removed errors.} G2L predicts 15k fewer lanes than default clustering on the same weights, yet 7k more correct ones
(Tab.~S6; examples in \cref{fig:qualitative}). The spurious and the over-extended lanes, which the loss of \cref{sec:decode} penalises directly, decrease by 48\,\% and 35\,\%.

\input{tables/tab_ablation}

\para{Another dense detector.} The grouping head takes the per-cell outputs and BEV features of a dense head as input. On BEV-LaneDet~\cite{bevlanedet} we partition its $200\times48$ keypoint grid into 960 tokens of
$5\times2$ cells and replace its embedding clustering with the grouping head, which is trained jointly with the detector in our setting, while the architecture is otherwise unchanged. F1 improves from 62.3 to 63.7 and precision from 65.2 to 70.3, whereas the same weights decoded by clustering remain at 62.4, as with our dense head (\cref{tab:assembly}; far-range error in Tab.~S7). On our detector at 360\x480 input, the grouping head improves F1 by 2.9 (Tab.~S8), raising precision from 57.2 to 69.7, while clustering on the same weights matches the dense baseline (61.8 vs.\ 61.8; Supp.~G).

\input{tables/fig_qualitative}

\subsection{Geometry source and design ablation}
\label{sec:ablation}

\para{Geometry source.} We train a variant whose queries also regress their lane curves, as per-instance methods do. Specifically, each query predicts its lane as a cubic lateral and a quadratic height polynomial of the
forward distance with a start and an end, supervised on its matched lane. The same weights are decoded in three ways (\cref{tab:ablation}, bottom): the geometry is taken from the dense head, the shape is taken from the polynomial, or both shape and extent are taken from the polynomial. Regressing the geometry does not improve F1 (67.5, the same as G2L-S), and the lanes are less accurate. On the same weights, the near-range lateral error is .214 from the query and .202 from the dense head, and the height error is also higher (Tab.~S8). Letting the queries also decide where their lanes end reduces precision from 71.0 to 69.9 and increases the far-range error to .229, which shows that the extent is also decided better by membership over cells. Height error shows the same trend: near-range $z$ error is .071\,m from the dense head versus .076\,m from the query (Tab.~S8).

\para{From a basic grouping head to G2L.} Replacing embedding clustering with the simplest grouping head, which uses token-level
membership and a hard mask decided by the column centre, improves F1 by 1.9 (\cref{tab:ablation}). However, its far-range lateral error increases to .291, as each cell of a member patch is included in the average with full weight, including cells whose predicted position lies off the lane.
Per-cell membership and the target of \cref{eq:target} improve F1 by a further 1.4 and reduce this error to .222, below the .237 of
the dense baseline decoded by clustering. Replacing the graded target of G2L-S with a hard 0/1 target increases the error to .235 (Tab.~S8). Over three runs, G2L-S outperforms the dense baseline by 3.5 F1 (67.4 vs.\ 63.9). Using flat-ground IPM instead of RPP reduces F1 by 3.2 on frames with an uphill or downhill slope of at least 2\,\%, where it samples misaligned features (\cref{sec:dense}), and by 0.5 overall (Tab.~S8; RPP surfaces in Fig.~S1).

\subsection{Efficiency and transfer}
\label{sec:deploy}

\input{tables/tab_latency}

\para{Latency.} We time G2L and 11 models of 7 other methods in TensorRT fp16 on the same Jetson Orin Nano Super (\cref{tab:latency}). The compared models are exported from their public OpenLane weights (our reproduction for BEV-LaneDet) with frame-by-frame operator parity (protocol and fp16 checks in Supp.~H). G2L-S maintains its F1 of 67.5 on the device and takes 12.1\,ms, whereas the dense baseline decoded by clustering takes 21.6\,ms. The grouping head replaces 11.2\,ms of CPU clustering with 1.5\,ms inside the network and 0.2\,ms on the host, at a cost
of 1.0\,M parameters and under 1\,GMAC. The other timed methods above 60 F1 are slower, ranging from 25.5\,ms for BEV-LaneDet to 197\,ms for HSDF-Lane (Tab.~S9). Since decoding is a fixed-shape tensor operation, the latency of G2L-S increases by 0.3\,ms from zero lanes to the most lanes in a frame, versus 10\,ms for clustering. Its p99 latency stays at 12.3\,ms, against 80.0--266.2\,ms for the compared clustering methods. G2L-S needs under a quarter of LATR's MACs, and G2L-B takes 25.6\,ms.

\input{tables/tab_apollo}

\para{Apollo.} When trained on Apollo (Supp.~I), G2L-S achieves 97.8 F (99.3 AP) on Balanced and the highest AP on Visual Variations (98.8). On Rare Subset, G2L-S and G2L-B share the highest AP (99.9, Tab.~S10). In-domain models train for 100 epochs on Balanced and Visual Variations (Rare Subset uses Balanced weights), and zero-shot inputs are normalised to the OpenLane virtual camera. In the zero-shot setting from OpenLane (\cref{tab:apollo}), G2L-B achieves the highest F and AP under
both thresholds, and G2L-S (ResNet-18) surpasses PersFormer (EfficientNet-B7) and the ResNet-50 GLane3D-Base and
LATR.

%% file: tables/tab_main.tex
\begin{table*}[t]
\centering\small
\setlength{\tabcolsep}{2.5pt}
\caption{\textbf{Comparison with the state of the art on OpenLane.} Compared numbers from the papers, F1@0.5\,m from GLane3D~\cite{glane3d};
$\dagger$: our reproduction (58.4 with the legacy evaluation); --: not reported; Input: as stated in each paper ($\ddagger$: not stated for this model; Rethinking: the setting of LATR, on which it builds; SGC-Lane: that of its ResNet-50 model); italic: G2L-S without the grouping head,
trained and decoded with embedding clustering; SD map: an SD-map prior at inference; bold / underline: best / second best F1. Ours: seed 0 (3-run mean
G2L-S 67.36\,$\pm$\,0.13, dense baseline 63.90\,$\pm$\,0.19).}
\label{tab:main}
\begin{tabular}{@{}lllccccccc@{}}
\toprule
& & & & & & \multicolumn{2}{c}{x error (m) $\downarrow$} & \multicolumn{2}{c@{}}{z error (m) $\downarrow$} \\
\cmidrule(lr){7-8}\cmidrule(l){9-10}
Method & Backbone & Input & F1 $\uparrow$ & F1@0.5\,m $\uparrow$ & Cat.\,Acc $\uparrow$ & near & far & near & far \\
\midrule
\multicolumn{10}{@{}l}{\emph{With LiDAR, multiple frames or map priors}} \\
SparseLaneSTP~\cite{sparselanestp} & R50 (multi-frame) & 720\x960 & 66.1 & -- & -- & .203 & .240 & .066 & .092 \\
HSDF-Lane~\cite{hsdflane} & R50 (LiDAR height, training) & 600\x800 & 66.3 & -- & -- & .201 & .223 & .088 & .114 \\
HSDF-Lane + FPN~\cite{hsdflane} & R50 (LiDAR height, training) & 600\x800 & 66.9 & -- & -- & .186 & .226 & .084 & .114 \\
SGC-Lane~\cite{sgclane} & Swin-B (SD map) & 720\x960$^\ddagger$ & 68.0 & -- & -- & .197 & .237 & .072 & .101 \\
\multicolumn{10}{@{}l}{\emph{Camera only, single frame}} \\
GLane3D-Lite~\cite{glane3d} & R18 & 384\x720 & 61.5 & 53.8 & -- & .221 & .252 & .073 & .101 \\
BEV-LaneDet~\cite{bevlanedet}$\dagger$ & R34 & 576\x1024 & 62.1 & -- & -- & .212 & .247 & .088 & .116 \\
ReManNet~\cite{remannet} & R18 & 360\x480 & 63.5 & -- & 92.8 & .222 & .265 & .069 & .089 \\
LATR~\cite{latr} & R50 & 720\x960 & 61.9 & 54.0 & 92.0 & .219 & .259 & .075 & .104 \\
GLane3D-Base~\cite{glane3d} & R50 & 384\x720 & 63.9 & 57.9 & -- & .193 & .234 & .065 & .090 \\
Rethinking~\cite{rethinking} & R50 & 720\x960$^\ddagger$ & 64.7 & -- & 92.8 & .205 & .255 & .074 & .105 \\
ReManNet~\cite{remannet} & R50 & 360\x480 & 65.7 & -- & 94.7 & .189 & .205 & .060 & .072 \\
GLane3D-Large~\cite{glane3d} & Swin-B & 512\x960 & 66.0 & 61.1 & -- & .170 & .203 & .063 & .087 \\
\multicolumn{10}{@{}l}{\emph{Ours (camera only, single frame)}} \\
\rowcolor{gray!12}
\emph{Dense baseline (clustering)} & \emph{R18} & \emph{600\x800} & \emph{64.1} & \emph{56.7} & \emph{89.7} & \emph{.207} & \emph{.237} & \emph{.069} & \emph{.101} \\
\rowcolor{gray!12}
G2L-S & R18 & 360\x480 & 64.7 & 57.2 & 91.4 & .211 & .238 & .074 & .106 \\
\rowcolor{gray!12}
G2L-S & R18 & 600\x800 & 67.5 & 60.7 & 92.7 & .190 & .222 & .069 & .099 \\
\rowcolor{gray!12}
G2L-B & R50 & 600\x800 & \underline{68.3} & \underline{61.8} & 93.5 & .195 & .216 & .066 & .095 \\
\rowcolor{gray!12}
G2L-D (frozen DINOv3) & ViT-B/16 & 600\x800 & \textbf{69.1} & \textbf{63.2} & 93.7 & .165 & .207 & .064 & .091 \\
\bottomrule
\end{tabular}
\end{table*}

%% file: tables/tab_assembly.tex
\begin{table}[t]
\centering\footnotesize
\setlength{\tabcolsep}{3pt}
\caption{\textbf{Assembly schemes on the same dense output.} $\Delta$F1: to G2L-S; last block: to G2L on
BEV-LaneDet; differences are computed before rounding. Linkers, adjacency and tuned clustering use their validation optimum, G2L fixed parameters.
BEV-LaneDet with its original recipe: 62.1 (\cref{tab:main}). --: reference row or not measured. Bold: best F1 per block.}
\label{tab:assembly}
\begin{tabularx}{\linewidth}{@{}>{\raggedright\arraybackslash}Xccccc@{}}
\toprule
Assembly & F1 $\uparrow$ & $\Delta$F1 & P & R & \shortstack{F1@\\0.5\,m $\uparrow$} \\
\midrule
\multicolumn{6}{@{}l}{\emph{Same G2L-S weights, only the decoding replaced}} \\
Clustering (default) & 63.9 & $-$3.5 & 58.2 & 70.9 & 56.4 \\
Clustering (tuned on val) & 65.7 & $-$1.7 & 67.7 & 63.9 & 59.0 \\
Greedy row linking & 63.7 & $-$3.8 & 65.8 & 61.7 & 57.1 \\
Hungarian row linking & 64.2 & $-$3.3 & 66.3 & 62.2 & 57.5 \\
\rowcolor{gray!12}
G2L & \textbf{67.5} & -- & 71.1 & 64.2 & 60.7 \\
\multicolumn{6}{@{}l}{\emph{Separately trained networks}} \\
Dense baseline, clustering & 64.1 & $-$3.4 & 58.8 & 70.5 & 56.7 \\
Dense baseline + learned adjacency~\cite{glane3d} & \textbf{64.2} & $-$3.2 & 71.1 & 58.6 & 59.2 \\
\multicolumn{6}{@{}l}{\emph{Dense baseline frozen, only the assembly module trained (8 epochs)}} \\
Learned adjacency~\cite{glane3d} & 64.0 & $-$3.5 & 71.3 & 58.1 & -- \\
\rowcolor{gray!12}
G2L grouping head & \textbf{66.1} & $-$1.3 & 72.1 & 61.1 & -- \\
\multicolumn{6}{@{}l}{\emph{BEV-LaneDet dense head (R34, our training setting)}} \\
Clustering & 62.3 & $-$1.4 & 65.2 & 59.7 & -- \\
\rowcolor{gray!12}
G2L & \textbf{63.7} & -- & 70.3 & 58.3 & -- \\
G2L weights, clustering & 62.4 & $-$1.4 & 65.2 & 59.7 & -- \\
\bottomrule
\end{tabularx}
\end{table}

%% file: tables/tab_ablation.tex
\begin{table}[t]
\centering\footnotesize
\setlength{\tabcolsep}{2.5pt}
\caption{\textbf{Design ablation} (full OpenLane training; bold: G2L-S). $\Delta$F1: seed-0 difference to G2L-S, computed before rounding. Over 3 runs: dense baseline
63.90\,$\pm$\,0.19, G2L-S 67.36\,$\pm$\,0.13, flat-ground IPM 66.94\,$\pm$\,0.14. Each step of the chain is listed in
Tab.~S8.}
\label{tab:ablation}
\begin{tabularx}{\linewidth}{@{}>{\raggedright\arraybackslash}Xcccccc@{}}
\toprule
Setting & F1 $\uparrow$ & $\Delta$F1 & P & R & \shortstack{x near\\(m) $\downarrow$} & \shortstack{x far\\(m) $\downarrow$} \\
\midrule
\multicolumn{7}{@{}l}{\emph{Cumulative}} \\
Dense baseline & 64.1 & $-$3.4 & 58.8 & 70.5 & .207 & .237 \\
+ grouping head (token-level membership) & 66.0 & $-$1.4 & 66.0 & 66.1 & .230 & .291 \\
\rowcolor{gray!12}
+ per-cell membership and target of \cref{eq:target} $=$ G2L-S & \textbf{67.5} & -- & 71.1 & 64.2 & .190 & .222 \\
\multicolumn{7}{@{}l}{\emph{Single change}} \\
Flat-ground IPM (no RPP) & 67.0 & $-$0.5 & 71.6 & 62.9 & .192 & .234 \\
\multicolumn{7}{@{}l}{\emph{Queries also regress the lane; one network, three read-outs}} \\
Geometry from the dense head & 67.3 & $-$0.1 & 70.9 & 64.1 & .202 & .224 \\
Geometry from the query & 67.5 & +0.0 & 71.0 & 64.3 & .214 & .222 \\
Geometry and extent from the query & 67.2 & $-$0.3 & 69.9 & 64.6 & .215 & .229 \\
\bottomrule
\end{tabularx}
\end{table}

%% file: tables/fig_qualitative.tex
\begin{figure}[t]
\centering
\includegraphics[width=\linewidth]{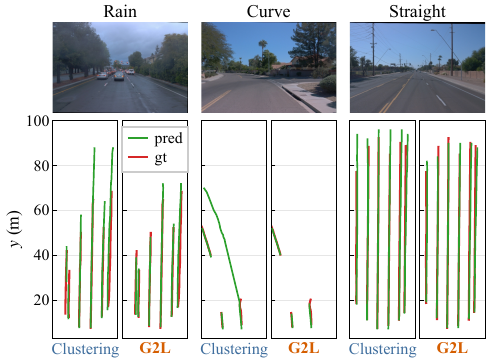}
\vspace{-6mm}
\caption{\textbf{Clustering versus G2L on the same G2L-S weights} (OpenLane val; BEV 3--100\,m, $\pm$10\,m; ground
truth in red, predicted lanes in green). In the three frames, clustering extends a lane 23, 49 and 17\,m beyond the end of its ground truth; every lane of G2L ends within 7\,m of the end of its ground truth.}
\label{fig:qualitative}
\end{figure}

%% file: tables/tab_latency.tex
\begin{table}[t]
\centering\scriptsize
\setlength{\tabcolsep}{2.5pt}
\caption{\textbf{Efficiency on a Jetson Orin Nano Super} (batch 1, TensorRT fp16; inference plus post-processing,
ms). Params and MACs at the input size of each model (Tab.~S9). $\dagger$: our reproduction; $*$: GPU
post-processing in the official code; $\diamond$: partly in fp32 (Supp.~H). F1: G2L, the dense baseline and $\dagger$ on the full validation set,
compared methods from their papers (PersFormer: the v1.2 result of its official repository). Bold: best per column; underline: second-best F1.}
\label{tab:latency}
\begin{tabularx}{\linewidth}{@{}>{\raggedright\arraybackslash}Xlcccc@{}}
\toprule
Method & Post-proc. & \shortstack{Params\\(M)} & \shortstack{MACs\\(G)} & p50 / p99 $\downarrow$ & F1 $\uparrow$ \\
\midrule
\rowcolor{gray!12}
G2L-S (R18) & in graph & 22.2 & 32.1 & \textbf{12.1} / \textbf{12.3} & \underline{67.5} \\
Anchor3DLane~\cite{anchor3dlane} (R18) & NMS$*$ & \textbf{12.2} & 38.0 & \textbf{12.1} / 13.4 & 53.1 \\
Anchor3DLane++~\cite{anchor3dlanepp} (R18) & NMS$*$ & 217.4 & 40.3 & 14.0 / 14.9 & 57.9 \\
\rowcolor{gray!12}
\emph{Dense baseline (R18)} & clustering & 21.2 & \textbf{31.3} & 21.6 / 30.2 & 64.1 \\
BEV-LaneDet~\cite{bevlanedet}$\dagger$ (R34) & clustering & 43.2 & 54.6 & 25.5 / 80.0 & 62.1 \\
\rowcolor{gray!12}
G2L-B (R50) & in graph & 46.9 & 80.9 & 25.6 / 26.6 & \textbf{68.3} \\
LATR~\cite{latr}$\diamond$ (R50) & threshold$*$ & 48.2 & 144.2 & 62.2 / 62.8 & 61.9 \\
PersFormer~\cite{persformer} (EffNet-B7) & NMS$*$ & 61.6 & 92.2 & 82.0 / 84.3 & 53.1 \\
HSDF-Lane + FPN~\cite{hsdflane}$\diamond$ (R50) & clustering & 35.2 & 113.1 & 130.1 / 211.3 & 66.9 \\
SC-Lane~\cite{sclane} (R50) & clustering & 90.0 & 329.1 & 190.7 / 264.3 & 64.3 \\
\bottomrule
\end{tabularx}
\end{table}

%% file: tables/tab_apollo.tex
\begin{table}[t]
\centering\small
\setlength{\tabcolsep}{3pt}
\caption{\textbf{Zero-shot on Apollo Balanced} (trained on OpenLane, no adaptation). Compared numbers are from the
supplementary material of GLane3D~\cite{glane3d}; in-domain results in Tab.~S10. Bold: best per column.}
\label{tab:apollo}
\begin{tabular}{@{}llcc@{}}
\toprule
Method & Backbone & 1.5\,m F / AP $\uparrow$ & 0.5\,m F / AP $\uparrow$ \\
\midrule
PersFormer~\cite{persformer} & EffNet-B7 & 53.2 / -- & 17.4 / -- \\
LATR~\cite{latr} & R50 & 34.3 / 51.2 & 19.0 / 27.8 \\
GLane3D-Base~\cite{glane3d} & R50 & 54.9 / 64.0 & 40.7 / 44.2 \\
GLane3D-Large~\cite{glane3d} & Swin-B & 58.9 / 64.9 & 42.6 / 44.4 \\
\rowcolor{gray!12}
G2L-S & R18 & 57.2 / 65.4 & 42.1 / 48.0 \\
\rowcolor{gray!12}
G2L-B & R50 & \textbf{62.5} / \textbf{69.3} & \textbf{48.5} / \textbf{54.3} \\
\bottomrule
\end{tabular}
\end{table}

%% file: sec/5_conclusion.tex
\section{Conclusion}
\label{sec:conclusion}

We presented Grid2Lane, which separates the two kinds of quantities that describe a lane. A dense head over a road-profile prior estimates the per-cell
geometry, and a fixed set of queries makes the per-lane decisions of existence and extent under whole-lane supervision. It achieves the highest F1 on OpenLane with all three backbones, outperforming every published ResNet method with ResNet-18 and all published methods with ResNet-50 and DINOv3. On identical dense outputs, the per-lane decisions of G2L improve the whole precision--recall curve, and the same grouping head replaces the clustering in BEV-LaneDet, whose architecture is otherwise unchanged. With decoding inside the network, G2L-S
runs in 12.1\,ms on a Jetson Orin Nano Super. We expect the same division of labour to apply to other tasks that assemble thin instances from a dense field, such as 2D lane
detection, online map construction and keypoint grouping (Supp.~A).

%% file: supp/n01_related.tex
\section{Where geometry and instances come from\texorpdfstring{~(Sec.~2)}{ (Sec. 2)}}
\label{supp:related}

\Cref{tab:s3a} places the methods of the paper, together with representative methods from 2D lane detection, online map construction and keypoint grouping, on the two axes of Sec.~2:
where the geometry comes from and where the instances come from. 2D lane detection follows the same two routes. LaneAF~\cite{laneaf} clusters lane pixels using affinity fields and GANet~\cite{ganet} associates keypoints
with lane start points. In contrast, LSTR~\cite{lstr} predicts lanes as a set of polynomials, and CondLaneNet~\cite{condlanenet} detects each
instance first and predicts its row-wise location using instance-conditioned kernels, so that the geometry comes from the instance, as in GroupLane~\cite{grouplane}. Online map construction has similarly moved from BEV
segmentation with embedding clustering (HDMapNet~\cite{hdmapnet}) to set prediction of vectorised map elements
(MapTR~\cite{maptr}, MGMap~\cite{mgmap}), or query masks followed by per-element point regression in a second stage (Mask2Map~\cite{mask2map}). For keypoint grouping in human pose estimation, CenterGroup~\cite{centergroup} extracts keypoint and person-centre peaks from dense heatmaps by peak NMS and associates the keypoints with those detected centres via attention, whereas G2L obtains sub-cell positions from the dense head and decides whole lanes by set prediction without post-processing.

\begin{table*}[tbp]
\centering\scriptsize
\setlength{\tabcolsep}{3pt}
\caption{\textbf{Where geometry and instances come from.} Post-processing lists the data-dependent steps at inference. Fixed operations, such as a score threshold on a fixed set of outputs, are in parentheses.}
\label{tab:s3a}
\begin{tabularx}{\linewidth}{@{}>{\raggedright\arraybackslash}p{0.2\linewidth}>{\raggedright\arraybackslash}p{0.24\linewidth}>{\raggedright\arraybackslash}p{0.24\linewidth}>{\raggedright\arraybackslash}X@{}}
\toprule
Method & Geometry & Instances (supervision unit) & Post-processing \\
\midrule
PersFormer~\cite{persformer}, Anchor3DLane~\cite{anchor3dlane}, PVALane~\cite{pvalane} & anchor regression & anchors (per anchor) & NMS \\
LATR~\cite{latr}, DynaPlane-Lane~\cite{dynaplane} & query regression & queries (per lane) & none (score threshold) \\
GroupLane~\cite{grouplane} & row classification per channel group & channel groups (per lane) & none \\
TopoMask / V2 / V3~\cite{topomask,topomaskv2,topomaskv3} & mask expectation (V2: fused with a B\'ezier regression head; V3: mask pixels shifted by offset and height heads of the decoder) & query masks over BEV pixels (per lane) & polynomial fitting, arc-length resampling (V2, V3) \\
Mask2Map~\cite{mask2map} & second-stage point regression & query masks (per element) & none \\
BEV-LaneDet~\cite{bevlanedet}, HSDF-Lane~\cite{hsdflane} & dense head & embedding clustering (per cell) & clustering \\
GLane3D~\cite{glane3d} & dense keypoints, refined & learned adjacency + Dijkstra (per edge) & point NMS, graph search \\
CenterGroup~\cite{centergroup} (human pose) & dense keypoint heatmaps & attention grouping to centres & heatmap peak NMS \\
\textbf{G2L} & \textbf{dense head on the road-profile prior} & \textbf{per-cell membership of queries (per lane)} & \textbf{none (thresholds, weighted average)} \\
\bottomrule
\end{tabularx}
\end{table*}

%% file: supp/n04_group.tex
\section{Grouping head, membership target and decoding\texorpdfstring{~(Secs.~3.3--3.5)}{ (Secs. 3.3--3.5)}}
\label{supp:group}

\para{Structure.} The 720 patch tokens are projected by a two-layer MLP and pass through two pre-norm self-attention layers. The decoder (3 layers, 24 queries, 128 dimensions; Sec.~3.3) has 4 heads and an FFN width of 256, and the attention mask of the first layer comes from the prediction of the initial queries.
The existence score is a separate sigmoid output (weight 1.0 for unmatched queries), and the category is a 21-way softmax
supervised on matched queries. The matching cost of query $q$ and lane $l$ is $-2\,\sigma(\hat o_q)-p_q(\kappa_l)+5\,\mathrm{BCE}(m_q,M_l)+5\,\mathrm{Dice}(m_q,M_l)$,
with $p_q(\kappa_l)$ the predicted probability of the category of $l$ and $M_l$ its cell mask. The matching cost and the existence target use the hard ground-truth mask, whereas the graded target of Eq.~(3) is used only in the BCE and Dice of the mask, computed on all 4,320 cells. Ground-truth lanes with fewer
than 2 member cells are not matched.

\para{Token adapter.} On each of the three rows of a 3\x2 patch, the cell with the higher objectness is selected. Their objectness,
offset entropy, occupancy, stop-gradient $\Yh,\hat Z$ and 4-dimensional embeddings form the token, together with the patch-mean BEV
feature, the category embedding of the highest-scoring cell and a Fourier encoding of the
score-weighted position.

\para{Number of queries.} A validation frame has 4.07 lanes on average, 12 at the 99th percentile and at most 20. A training frame has 4.18, 13 and at most 23, and OpenLane reports at most 24~\cite{persformer}. Setting $Q{=}24$ therefore covers the dataset maximum and retains a compact $24\times128$ query representation.

\para{Design for lanes.} Because a lane is a thin curve, the grouping head has five lane-specific designs. (i) The keys are 720 tokens that carry the dense-head outputs and are shared by all layers. (ii) Membership is predicted on all 4,320 cells (Eq.~(2)), with losses and matching
on all cells without point sampling. (iii) The target is set by the dense prediction, graded and exclusive
(Eq.~(3)). (iv) The existence score is separate from the category and has mask quality as its target
(\cref{eq:objectness}). (v) The read-out is a membership threshold and a per-row weighted average of the dense geometry
(Eq.~(4)). The decoder uses masked attention on positions with membership $\ge0.5$ in the previous layer, per-layer Hungarian matching and a BCE plus Dice mask loss~\cite{mask2former}.

\para{Relation to TopoMask.} In the TopoMask family~\cite{topomask,topomaskv2,topomaskv3}, developed for road-topology detection, a query mask over the BEV raster provides both the instance and its geometry (from mask pixels in V1, fused with a B\'ezier head in V2, or shifted by decoder offset and height heads in V3, followed by post-network curve extraction; \cref{tab:s3a}). G2L decouples the two in a simple way. The mask only selects cells, whereas the position is the weighted average of the sub-cell positions that the instance-agnostic dense head predicts for them (Eq.~(4)). As a result, the geometry is more accurate than the polynomial regressed by the same queries, while the extent is decided better by membership than by that polynomial (Sec.~4.4, \cref{tab:s2a}). The decoupled grouping head can also be trained on a frozen dense detector and attached to BEV-LaneDet (\cref{tab:s2b}). Decoding requires no curve fitting and is one static graph.

\para{Supervision targets.} The membership target of Eq.~(3) is recomputed at each iteration from the ground truth and the stop-gradient lateral positions of the dense head, which the grouping head also receives in its tokens. It is thus a deterministic function of the ground truth and the dense prediction. For a matched query, the existence target is the Dice between its membership and the hard ground-truth
mask $M_{\pi(q)}$ (cells with a positive value in Eq.~(3)), so that the score reflects grouping quality~\cite{gfl,varifocalnet,aligndetr}:
\begin{equation}
t_q=\sg\!\left(\frac{2\sum_{rc}\sigma(m_{q,rc})\,M_{\pi(q),rc}}{\max\!\big(1,\ \sum_{rc}(\sigma(m_{q,rc})+M_{\pi(q),rc})\big)}\right),
\label{eq:objectness}
\end{equation}
with $\pi$ the matching; unmatched queries have target 0.

\para{Decoding.} Each cell is assigned to at most one retained query (Sec.~3.5). A lane therefore covers the rows on which it has a member cell and ends at its last member row. These rows are marked valid in the output, and the category of a lane is that of its query. All OpenLane and BEV-LaneDet experiments use the fixed thresholds $(\theta_e,\theta_m){=}(0.4,0.8)$ across backbones and input resolutions, and Apollo uses the same membership threshold $\theta_m{=}0.8$ (Supp.~I). Threshold sensitivity is analysed in Supp.~F.

%% file: supp/n03_dense.tex
\section{Dense baseline and road-profile prior\texorpdfstring{~(Sec.~3.2)}{ (Sec. 3.2)}}
\label{supp:dense}

\begin{figure*}[tbp]
\centering
\includegraphics[width=0.60\linewidth]{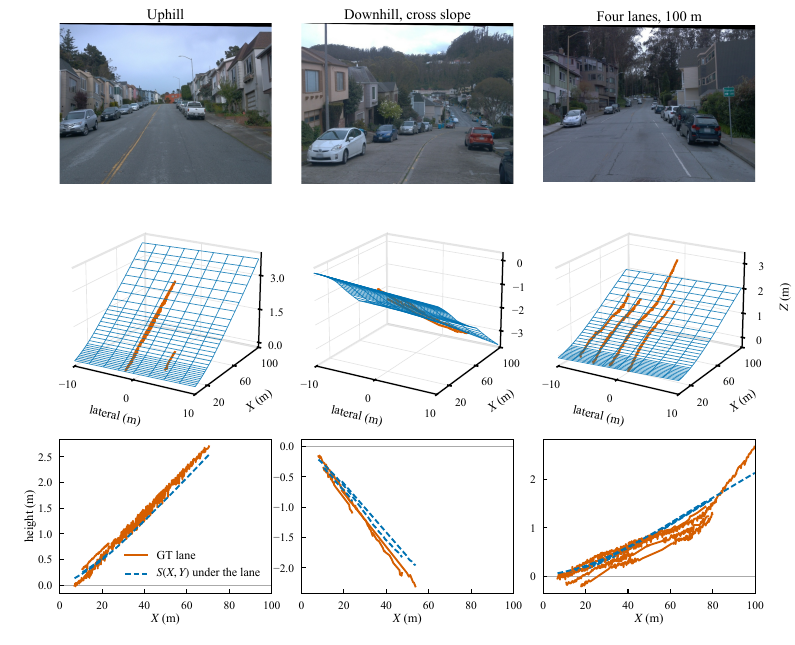}
\caption{\textbf{Road surfaces predicted from a single image} (G2L-S, ``up \& down'' scenario of the OpenLane
validation set). Row 1: input. Row 2: the RPP surface $S(X,Y)$ (blue mesh, 3--100\,m, $\pm$10\,m) and the
ground-truth lanes (orange). Row 3: surface height below the ground-truth lanes (blue dashed) and ground-truth height
(orange). From left: an uphill road whose slope increases from about 2\,\% to 5\,\% (3.9\,m within 100\,m), a downhill road with a 4.8\,\% cross slope, and a gentle slope on a four-lane
road.}
\label{fig:s11}
\end{figure*}

\para{Dense baseline.} The \emph{dense baseline} of the paper is this dense head with the road-profile prior and the
auxiliary branches of Supp.~D, trained without the grouping head and decoded by embedding clustering (Supp.~F).

\para{Grid and input.} The row spacing is 0.5/1/2\,m from near to far. The row-wise head represents a lane as a function of the forward distance, an assumption that holds for 99.9\,\% of the ground-truth lanes that extend at least 10\,m (65,871 of 65,932 on every second validation frame). $X$ is forward, $Y$ left and $Z$ up in the
ego frame (\cref{fig:s3d} uses the official axes, $x$ lateral and $y$ forward). Images are first warped by a fixed homography to a virtual
camera 2.116\,m high, as in BEV-LaneDet~\cite{bevlanedet}. For G2L-S, the neck has 64/128/256/512
channels, the BEV features have $D{=}128$ channels and the U-shaped trunk has 128/256/512. G2L-B uses 128/256/512/512, $D{=}192$ and
192/384/768. The network outputs 24 queries \x\ 90 rows \x\ (lateral position, height, validity).

\para{Dense head.} There are 21 categories. The lateral offset has 32 bins over $[-d(r),d(r)]$ and the height
residual 48 bins over $[-6,6]$\,m. Cells just outside $d(r)$ (within half the in-row lateral sweep, or one row beyond either end) are ignored, a cell near several lanes
is assigned to the nearest one, and positives on rows with visibility below 0.5 have weight 0.3. Objectness uses
QFL~\cite{gfl} with the target $(1-\delta_c/d(r))^2$, where $\delta_c$ is the distance of the cell centre to the lane. From the third epoch on, this target is multiplied by the prediction quality of the cell, $\operatorname{clip}(1-|\sg(\Yh)-Y^{*}|/d(r),0,1)$. Offset and height use DFL~\cite{gfl} plus L1 on the expectation, and the height target is the ground truth
minus the stop-gradient road height.

\para{Why flat-ground IPM fails on slopes.} A road point $(X,Y,Z)$ appears in the flat-ground BEV at
$\bar X=hX/(h-Z)$, $\bar Y=hY/(h-Z)$ for a camera height $h$, and its vertical image offset from the flat-ground sample is
$\Delta v\approx f_vZ/X$~\cite{genlanenet}. For a constant grade $\psi$ this is $f_v\psi$, independent of distance:
about 20\,px at $|\psi|=2\,\%$. For a lane 3.75\,m to the side, the lateral offset reaches 0.9--1.5\,m at a distance of 20--30\,m, the order of the 1.5\,m matching threshold.

\para{Surface.} The grade $g_k$ and cross slope $e_k$ are given at nodes $X_k=0,30,60,100$\,m and interpolated
linearly. Integrating the grade yields a profile that is quadratic on each segment, with continuous height and slope:
\begin{equation}
\medmuskip=2mu\thickmuskip=3mu
\begin{aligned}
S_c(X)&=\bar S_k+g_k(X-X_k)+\frac{g_{k+1}-g_k}{2L_k}(X-X_k)^2,\\
\bar S_k&=\sum\nolimits_{j<k}\frac{L_j}{2}(g_j+g_{j+1}),
\end{aligned}
\label{eq:surface}
\end{equation}
with $L_k=X_{k+1}-X_k$, and $S(X,Y)=S_c(X)+e(X)\,Y$, the ``grade sections plus vertical curves'' of road design. The parameters are regressed
per frame through a bounded tanh. The output layer is zero-initialised, which makes training start from flat-ground IPM.

\para{In-layer refit.} $S$ is linear in its parameters $\mathbf p$, $S=\mathbf a(X,Y)^\top\mathbf p$. In training, $\mathbf p$ is refitted to the dense heights $\hat Z_i$ of the
cells with objectness at least 0.3 (weights $w_i=\sg(\sigma(o_i))$)
by one ridge regression with the network output $\mathbf p_{\text{net}}$ as the prior,
\begin{equation}
\begin{aligned}
\mathbf p^{*}&=\big(A^\top WA+\lambda I\big)^{-1}\big(A^\top W\hat{\mathbf z}+\lambda\,\mathbf p_{\text{net}}\big),\\
\lambda&=0.1\textstyle\sum_iw_i+10^{-3}.
\end{aligned}
\label{eq:refit}
\end{equation}
The refit is a differentiable least-squares layer~\cite{vangansbeke,optnet,ddn}. The refitted surface is used only in the road loss, and inference uses the network surface. \Cref{tab:s11b} compares road forms fitted to the ground
truth, and \cref{fig:s11} shows predicted surfaces.

\begin{table}[tbp]
\centering\footnotesize
\setlength{\tabcolsep}{3pt}
\caption{\textbf{Road forms fitted to the ground-truth lanes.} p90 residual at 3--20 / 20--40 / 40--60 / 60--100\,m;
hit rate: points within 10\,cm on frames with an uphill or downhill slope of at least 2\,\%.}
\label{tab:s11b}
\begin{tabularx}{\linewidth}{@{}>{\raggedright\arraybackslash}Xcccc@{}}
\toprule
Road form & Params & \shortstack{Mean\\(cm)} & p90 (cm) & Hit rate \\
\midrule
\textbf{RPP} & 8 & \textbf{3.6} & \textbf{5.5 / 8.5 / 9.1 / 9.2} & \textbf{94.5\,\%} \\
Grade only ($e\equiv0$) & 4 & 5.9 & 8.5 / 14.8 / 15.2 / 14.9 & 79.6\,\% \\
Single plane (constant grade) & 1 & 8.1 & 11.8 / 19.3 / 18.4 / 22.1 & 36.5\,\% \\
\bottomrule
\end{tabularx}
\end{table}

%% file: supp/n05_train.tex
\section{Data, training, evaluation, reproductions and extended results\texorpdfstring{~(Secs.~4.1--4.2)}{ (Secs. 4.1--4.2)}}
\label{supp:train}

\para{Data.} OpenLane-1000, annotation v1.2: 157,807 training frames (659,870 lanes) and 39,981 validation frames
(162,776 lanes). The official evaluation scores 140,193 validation lanes (it excludes lanes entirely beyond
$\pm$10\,m laterally, outside 3--103\,m longitudinally, or with fewer than 2 visible points), which is the
denominator of recall in all tables.

\para{Reproductions.} Our reproduction of BEV-LaneDet (R34, 576\x1024, original 10-epoch setting) obtains 62.13 F1 under the
official evaluation and 58.43 under the legacy evaluation shipped with its code (58.4 in its paper). The legacy evaluation counts lanes beyond $\pm$10\,m (10.9\,\% of the annotations) as misses. We implement
GLane3D-Lite~\cite{glane3d} from its paper and supplementary material, with unspecified settings taken from
LSS~\cite{lss} and Deformable DETR~\cite{deformabledetr}. It reaches 62.3 F1, compared with 61.5 in the paper
(\cref{tab:s8}). The same implementation provides the learned-adjacency control of Sec.~4.3.

\begin{table}[htbp]
\centering\footnotesize
\setlength{\tabcolsep}{3pt}
\caption{\textbf{Reproduction of GLane3D-Lite} (official evaluation).}
\label{tab:s8}
\begin{tabular*}{\linewidth}{@{\extracolsep{\fill}}lccccc@{}}
\toprule
Setting & F1 & F1@0.5\,m & P & R & x near / far \\
\midrule
Paper~\cite{glane3d} & 61.5 & 53.8 & -- & -- & .221 / .252 \\
\textbf{Ours} & \textbf{62.3} & \textbf{55.1} & 64.5 & 60.1 & \textbf{.202} / \textbf{.245} \\
\bottomrule
\end{tabular*}
\end{table}

\para{Training.} We train with AdamW~\cite{adamw} (weight decay 0.01), batch size 32 and bfloat16 mixed precision for 16 epochs. The learning rate increases to $3\times10^{-4}$ within the first epoch and then remains constant. The grouping loss is ramped in during the fifth epoch and its gradient
reaches the dense layers from the seventh. Our models normalise images to the virtual camera and apply BEV-level (flip, yaw
$\pm2^\circ$, scaling $[0.9,1.1]$), image-level (zoom-in crop $[1,1.12]$)~\cite{bevdet}, GridMask~\cite{gridmask} and photometric augmentations, with dense targets regenerated online. On BEV-LaneDet,
we keep its official input and augmentation pipeline and change only the training schedule, retain the embedding loss as an auxiliary loss, and feed the 64-channel neck of its keypoint head to the grouping head.
ResNets start from ImageNet~\cite{imagenet} weights. We evaluate the EMA (0.9998) weights of the final epoch. Across epochs 10, 12, 14 and 16, the F1 of G2L-S remains between 67.5 and 67.8.

\para{Auxiliary branches.} The dense head has two auxiliary read-outs on our grid, namely those from which LaneNet~\cite{lanenet} and BEV-LaneDet~\cite{bevlanedet} form lanes: a binary lane-occupancy map, trained with BCE and Dice on a target that marks the positive cells within the lateral tolerance $d(r)$ of each valid row of each ground-truth lane, and a 4-dimensional per-cell embedding trained with the
pull/push loss~\cite{discloss}. Clustering decodes this embedding (Sec.~4.3). Both read-outs are also fed into the G2L token (Supp.~B).

\para{Loss weights.} Dense: objectness QFL 3, offset 0.5, height 0.2, category 0.1. Auxiliary: occupancy (BCE + Dice)
1.0, pull/push embedding~\cite{discloss} 0.5. Grouping: existence 2, category 1, mask BCE 5, mask Dice 5. Road: Huber on
the network and the refitted surface and a smoothness term, 0.5 each.

\para{Frozen DINOv3 backbone.} ViT-B/16~\cite{dinov3} tokens of blocks 3/6/9/12 are restored to strides 4--32 by
1\x1 and transposed convolutions, with a convolutional spatial-prior branch at strides 4 and 8 and 2
ConvNeXt~\cite{convnext} blocks per level. The rest is identical to G2L-B (34.1\,M trainable, 85.7\,M frozen parameters).

\para{Evaluation.} Lateral and height errors are computed at $X=3,\dots,102$\,m, with near and far separated at 40\,m.
Category accuracy follows the official rule.

\para{Extended results (\cref{tab:s6,tab:s6b}).} \Cref{tab:s6} groups published OpenLane methods by backbone and input modality, and \cref{tab:s6b} reports F1 across the six official scenarios. Adding the grouping head to the dense baseline increases F1 at both $360\times480$ (61.8 to 64.7) and $600\times800$ (64.1 to 67.5), and category accuracy increases from 87.9 to 91.4 and from 89.7 to 92.7. Scaling from ResNet-18 (G2L-S) to ResNet-50 (G2L-B) and frozen DINOv3 (G2L-D) improves F1 (67.5, 68.3 and 69.1) and category accuracy (92.7, 93.5 and 93.7), and reduces far-range error ($x$ far .222, .216 and .207; $z$ far .099, .095 and .091). Across scenarios (\cref{tab:s6b}), a G2L model achieves the highest F1 in five of the seven columns. G2L-B leads on intersections (60.5), G2L-D leads overall (69.1) and on up \& down slopes (64.2), and all three G2L models outperform the compared methods on curves (75.1 to 77.9) and merge \& split (69.2 to 71.4), where lane geometry and lane extent vary within the frame.

\begin{table*}[tbp]
\centering\footnotesize
\setlength{\tabcolsep}{5pt}
\caption{\textbf{Extended OpenLane results.} $\dagger$: our reproduction. Inputs: G2L 600\x800; Anchor3DLane++ and ReManNet 360\x480; GLane3D-Lite / Base 384\x720, Large 512\x960; BEV-LaneDet 576\x1024; LATR 720\x960; HSDF-Lane 600\x800. ``--'': not reported. Italic rows: G2L-S without the grouping head, trained and decoded with embedding clustering. $h$: LiDAR height maps in training; $t$: several frames at inference; $s$: two-frame consistency in training only; $m$: SD-map prior at inference; $l$: LiDAR input.}
\label{tab:s6}
\begin{tabular}{@{}llcccccc@{}}
\toprule
Method & Backbone & F1 & Cat.\,Acc & x near & x far & z near & z far \\
\midrule
\multicolumn{8}{@{}l}{\emph{Camera only, single frame: R18 / R34}} \\
Anchor3DLane++~\cite{anchor3dlanepp} & R18 & 57.9 & 91.4 & .232 & .265 & .076 & .102 \\
PVALane~\cite{pvalane} & R18 & 61.2 & 93.0 & .249 & .263 & .094 & .122 \\
GLane3D-Lite~\cite{glane3d} & R18 & 61.5 & -- & .221 & .252 & .073 & .101 \\
Depth3DLane~\cite{depth3dlane} & R34 & 61.5 & -- & .254 & .232 & .084 & .105 \\
BEV-LaneDet~\cite{bevlanedet}$\dagger$ & R34 & 62.1 & -- & .212 & .247 & .088 & .116 \\
GLane3D-Lite~\cite{glane3d}$\dagger$ & R18 & 62.3 & 90.4 & .202 & .245 & .072 & .106 \\
ReManNet~\cite{remannet} & R18 & 63.5 & 92.8 & .222 & .265 & .069 & .089 \\
\multicolumn{8}{@{}l}{\emph{Camera only, single frame: R50}} \\
GroupLane~\cite{grouplane} & R50 & 60.2 & 91.6 & .371 & .476 & .220 & .357 \\
LATR~\cite{latr} & R50 & 61.9 & 92.0 & .219 & .259 & .075 & .104 \\
PVALane~\cite{pvalane} & R50 & 62.7 & 93.4 & .232 & .259 & .092 & .118 \\
Depth3DLane~\cite{depth3dlane} & R50 & 62.9 & -- & .233 & .221 & .072 & .097 \\
DynaPlane-Lane~\cite{dynaplane} & R50 & 63.3 & 92.8 & .205 & .237 & .074 & .106 \\
TopoBDA~\cite{topobda} & R50 & 63.9 & -- & .224 & .243 & .069 & .101 \\
GLane3D-Base~\cite{glane3d} & R50 & 63.9 & -- & .193 & .234 & .065 & .090 \\
Rethinking~\cite{rethinking} & R50 & 64.7 & 92.8 & .205 & .255 & .074 & .105 \\
ReManNet~\cite{remannet} & R50 & 65.7 & 94.7 & .189 & .205 & .060 & .072 \\
\multicolumn{8}{@{}l}{\emph{Camera only, single frame: larger backbones}} \\
PVALane~\cite{pvalane} & Swin-B & 63.4 & 93.5 & .226 & .257 & .093 & .119 \\
GroupLane~\cite{grouplane} & ConvNeXt-B & 64.1 & 92.8 & .320 & .441 & .233 & .402 \\
Depth3DLane~\cite{depth3dlane} & Swin-B & 64.7 & -- & .197 & .157 & .069 & .094 \\
GLane3D-Large~\cite{glane3d} & Swin-B & 66.0 & -- & .170 & .203 & .063 & .087 \\
\multicolumn{8}{@{}l}{\emph{With LiDAR, multiple frames or map priors}} \\
HeightLane~\cite{heightlane} & R50$^{h}$ & 62.7 & -- & .240 & .266 & .116 & .165 \\
SC-Lane~\cite{sclane} & R50$^{h,s}$ & 64.3 & -- & .227 & .251 & .088 & .128 \\
SGC-Lane~\cite{sgclane} & R50$^{m}$ & 65.6 & -- & .204 & .254 & .076 & .107 \\
SparseLaneSTP~\cite{sparselanestp} & R50$^{t}$ & 66.1 & -- & .203 & .240 & .066 & .092 \\
HSDF-Lane / +FPN~\cite{hsdflane} & R50$^{h}$ & 66.3 / 66.9 & -- & .201 / .186 & .223 / .226 & .088 / .084 & .114 / .114 \\
DV-3DLane-Large~\cite{dv3dlane} & R50$^{l}$ & 66.8 & 93.3 & .115 & .134 & .029 & .049 \\
SGC-Lane~\cite{sgclane} & Swin-B$^{m}$ & 68.0 & -- & .197 & .237 & .072 & .101 \\
\multicolumn{8}{@{}l}{\emph{Ours (camera only, single frame)}} \\
\emph{Dense baseline, clustering (360\x480 input)} & R18 & \emph{61.8} & \emph{87.9} & \emph{.211} & \emph{.251} & \emph{.072} & \emph{.105} \\
\emph{Dense baseline, clustering} & R18 & \emph{64.1} & \emph{89.7} & \emph{.207} & \emph{.237} & \emph{.069} & \emph{.101} \\
G2L-S (360\x480 input) & R18 & 64.7 & 91.4 & .211 & .238 & .074 & .106 \\
G2L-S & R18 & 67.5 & 92.7 & .190 & .222 & .069 & .099 \\
G2L-B & R50 & 68.3 & 93.5 & .195 & .216 & .066 & .095 \\
G2L-D (frozen DINOv3) & ViT-B/16 & 69.1 & 93.7 & .165 & .207 & .064 & .091 \\
\bottomrule
\end{tabular}
\end{table*}

\begin{table*}[tbp]
\centering\footnotesize
\setlength{\tabcolsep}{5pt}
\caption{\textbf{F1 per scenario} (sorted by ``All''; compared numbers from their papers, PersFormer the v1.2 result of its official repository, LaneCPP from its Tab.~4; $h$, $s$, $t$, $l$, $m$ as in \cref{tab:s6}). Bold: best per column. G2L-S with ResNet-18 outperforms the compared methods on curves and merge \& split, and a G2L
model achieves the highest F1 in five of the seven columns.}
\label{tab:s6b}
\begin{tabular}{@{}llccccccc@{}}
\toprule
Method & Backbone & All & Up \& down & Curve & Extreme weather & Night & Intersection & Merge \& split \\
\midrule
Anchor3DLane~\cite{anchor3dlane} & R18 & 53.1 & 45.5 & 56.2 & 51.9 & 47.2 & 44.2 & 50.5 \\
PersFormer~\cite{persformer} & EffNet-B7 & 53.1 & 46.8 & 58.7 & 54.0 & 48.4 & 41.4 & 52.5 \\
LaneCPP~\cite{lanecpp} & EffNet & 60.3 & 53.6 & 64.4 & 56.7 & 54.9 & 52.0 & 58.7 \\
GLane3D-Lite~\cite{glane3d} & R18 & 61.5 & 55.6 & 69.1 & 56.6 & 56.6 & 52.9 & 61.3 \\
LATR~\cite{latr} & R50 & 61.9 & 55.2 & 68.2 & 57.1 & 55.4 & 52.3 & 61.5 \\
BEV-LaneDet~\cite{bevlanedet}$\dagger$ & R34 & 62.1 & 53.0 & 68.8 & 56.3 & 55.5 & 52.8 & 59.3 \\
Anchor3DLane++~\cite{anchor3dlanepp} & R50 (720\x960) & 62.4 & 54.1 & 68.4 & 58.3 & 55.4 & 53.1 & 61.1 \\
PVALane~\cite{pvalane} & R50 & 62.7 & 54.1 & 67.3 & 62.0 & 57.2 & 53.4 & 60.0 \\
HeightLane~\cite{heightlane} & R50$^{h}$ & 62.7 & 53.6 & 69.3 & 55.4 & 54.6 & 54.1 & 61.1 \\
DynaPlane-Lane~\cite{dynaplane} & R50 & 63.3 & 55.7 & 69.8 & 58.0 & 56.6 & 54.4 & 62.1 \\
GLane3D-Base~\cite{glane3d} & R50 & 63.9 & 58.2 & 71.1 & 60.1 & 60.2 & 55.0 & 64.8 \\
SC-Lane~\cite{sclane} & R50$^{h,s}$ & 64.3 & 54.6 & 70.7 & 58.1 & 56.5 & 56.1 & 63.0 \\
Rethinking~\cite{rethinking} & R50 & 64.7 & 55.3 & 71.5 & 58.5 & 58.5 & 55.5 & 65.5 \\
Depth3DLane~\cite{depth3dlane} & Swin-B & 64.7 & 58.4 & 71.3 & 60.7 & 61.2 & 55.4 & 65.0 \\
SGC-Lane~\cite{sgclane} & R50$^{m}$ & 65.6 & 56.9 & 72.4 & 58.7 & 58.6 & 57.1 & 65.5 \\
ReManNet~\cite{remannet} & R50 & 65.7 & 63.2 & 67.9 & \textbf{68.6} & \textbf{65.3} & 60.2 & 59.9 \\
GLane3D-Large~\cite{glane3d} & Swin-B & 66.0 & 61.7 & 72.7 & 63.8 & 62.0 & 57.9 & 67.7 \\
SparseLaneSTP~\cite{sparselanestp} & R50$^{t}$ & 66.1 & 57.3 & 73.0 & 60.1 & 58.3 & 58.2 & 66.5 \\
HSDF-Lane~\cite{hsdflane} & R50$^{h}$ & 66.3 & 58.9 & 73.7 & 60.7 & 57.4 & 58.3 & 65.7 \\
DV-3DLane-Large~\cite{dv3dlane} & R50$^{l}$ & 66.8 & 61.1 & 71.5 & 64.9 & 63.2 & 58.6 & 62.8 \\
HSDF-Lane + FPN~\cite{hsdflane} & R50$^{h}$ & 66.9 & 58.2 & 74.2 & 60.5 & 59.6 & 59.2 & 66.8 \\
\textbf{G2L-S} & R18 & 67.5 & 58.2 & 75.1 & 61.6 & 61.3 & 59.7 & 69.2 \\
\textbf{G2L-B} & R50 & 68.3 & 60.2 & 75.4 & 62.6 & 63.0 & \textbf{60.5} & 70.4 \\
\textbf{G2L-D} (frozen DINOv3) & ViT-B/16 & \textbf{69.1} & \textbf{64.2} & \textbf{77.9} & 65.1 & 64.2 & 60.1 & \textbf{71.4} \\
\bottomrule
\end{tabular}
\end{table*}

%% file: supp/n02_error.tex
\section{Where lane assembly goes wrong\texorpdfstring{~(Sec.~4.3)}{ (Sec. 4.3)}}
\label{supp:error}

\para{Types of unmatched predictions.} The classification uses only the two thresholds of the official evaluation
(a sample-point distance of 1.5\,m and a ratio of 75\,\%). A predicted lane is correct if at least 75\,\% of its
visible sample points agree with the ground-truth lane that the official matching assigns to it. The unmatched ones are classified in the following order. \emph{Over-extended}: it recalls the matched ground truth, but fewer than 75\,\% of its own
points agree. \emph{Spurious}: no
sample point agrees with any ground truth. \emph{Fragment / split / merge}: at least 75\,\% of its points lie on one
or several ground-truth lanes, but it is not matched as correct. The remaining ones are classified as \emph{partial overlap}
(\cref{tab:s2c}).

\para{Error breakdown (\cref{tab:s2c}).} Across all four clustering rows of \cref{tab:s2c}, over-extended and spurious predictions account for 80--84\,\% of the unmatched lanes, whereas fragments, splits and merges account for 5--8\,\%. On identical G2L-S weights, replacing clustering with the grouping head reduces unmatched predictions from 57,405 to 35,493 ($-21{,}912$) and increases correct predictions from 80,005 to 87,383 ($+7{,}378$). Spurious lanes decrease by 48\,\% (14,625 to 7,602), over-extended lanes by 35\,\% (33,426 to 21,644), and fragments, splits and merges by 26\,\% (3,010 to 2,232). Replacing clustering in BEV-LaneDet shows the same trend, with 5,087 more correct lanes and 6,236 fewer unmatched ones. The two dominant false-positive modes alter the predicted lane layout in different ways: a spurious prediction places a nonexistent lane beside the roadway (Fig.~1, left), whereas an over-extended prediction continues a lane boundary 17--49\,m beyond its ground-truth end (Fig.~4) instead of stopping where the marking ends, as G2L-S does at intersections and merge-and-split zones (\cref{fig:jetson_inter,fig:jetson_merge}). Supervising existence and extent on each whole lane suppresses both error modes and improves the precision--recall curve across thresholds (Sec.~4.3).

\begin{table*}[tbp]
\centering\scriptsize
\setlength{\tabcolsep}{3.5pt}
\caption{\textbf{Unmatched predictions by type} on the full validation set (140,193 ground-truth lanes). Precision
($\text{Correct}/\text{Predicted}$) and recall ($(140{,}193-\text{Missed GT})/140{,}193$) agree with the official
evaluation, as an over-extended prediction is unmatched for precision yet still recalls its ground-truth lane. $\dagger$: our reproduction.}
\label{tab:s2c}
\begin{tabularx}{\linewidth}{@{}>{\raggedright\arraybackslash}Xrrrrrrrr@{}}
\toprule
Weights $\cdot$ assembly & Predicted & Correct & Unmatched & Over-extended & Spurious & Fragment / split / merge & Partial overlap & Missed GT \\
\midrule
BEV-LaneDet~\cite{bevlanedet}$\dagger$ $\cdot$ clustering & 112,451 & 76,492 & 35,959 & 22,472 (62\,\%) & 6,551 (18\,\%) & 3,009 (8\,\%) & 3,927 (11\,\%) & 60,028 \\
Dense baseline $\cdot$ clustering & 136,297 & 80,081 & 56,216 & 32,976 (59\,\%) & 14,325 (25\,\%) & 2,970 (5\,\%) & 5,945 (11\,\%) & 41,311 \\
G2L-S weights $\cdot$ clustering & 137,410 & 80,005 & 57,405 & 33,426 (58\,\%) & 14,625 (25\,\%) & 3,010 (5\,\%) & 6,344 (11\,\%) & 40,767 \\
G2L-S weights $\cdot$ \textbf{G2L} & 122,876 & \textbf{87,383} & \textbf{35,493} & 21,644 (61\,\%) & 7,602 (21\,\%) & 2,232 (6\,\%) & 4,015 (11\,\%) & 50,227 \\
BEV-LaneDet (our setting) $\cdot$ clustering & 116,084 & 75,707 & 40,377 & 24,602 (61\,\%) & 7,979 (20\,\%) & 3,292 (8\,\%) & 4,504 (11\,\%) & 56,516 \\
BEV-LaneDet (our setting) $\cdot$ \textbf{G2L} & 114,935 & \textbf{80,794} & \textbf{34,141} & 20,734 (61\,\%) & 6,495 (19\,\%) & 2,838 (8\,\%) & 4,074 (12\,\%) & 58,491 \\
\bottomrule
\end{tabularx}
\end{table*}

%% file: supp/n07_assembly.tex
\section{Per-lane decisions on the same dense output\texorpdfstring{~(Sec.~4.3)}{ (Sec. 4.3)}}
\label{supp:assembly}

\begin{table*}[tbp]
\centering\footnotesize
\setlength{\tabcolsep}{4pt}
\caption{\textbf{Assembly schemes} (full version of Tab.~3 of the paper). Rows marked $\circ$ are separately trained
networks; all other rows use the G2L-S checkpoint with only the decoding replaced. Last block: BEV-LaneDet in our
training setting (Tab.~3); its third row is the G2L checkpoint decoded by clustering. Bold: best F1 per block.}
\label{tab:s2b}
\begin{tabularx}{\linewidth}{@{}>{\raggedright\arraybackslash}Xccccc@{}}
\toprule
Assembly & F1 & F1@0.5\,m & P & R & x far \\
\midrule
Greedy row linking (grid-search optimum: threshold 0.4, gate 1.0\,m) & 63.69 & 57.07 & 65.77 & 61.74 & .226 \\
Hungarian row linking (optimum: threshold 0.4, gate 2.0\,m) & 64.20 & 57.50 & 66.33 & 62.20 & .227 \\
Embedding clustering~\cite{bevlanedet} (default: threshold 0.3, merge distance 3.0) & 63.95 & 56.36 & 58.22 & 70.92 & .249 \\
Embedding clustering (tuned on val: threshold 0.4, merge distance 3.5) & 65.75 & 58.96 & 67.71 & 63.89 & .227 \\
$\circ$ Dense baseline (trained for clustering, default clustering) & 64.11 & 56.74 & 58.75 & 70.53 & .237 \\
$\circ$ Dense baseline, greedy row linking (optimum: threshold 0.4, gate 1.0\,m) & 63.60 & -- & 66.46 & 60.98 & -- \\
$\circ$ Dense baseline, Hungarian row linking (optimum: threshold 0.4, gate 2.0\,m) & 64.04 & -- & 66.89 & 61.42 & -- \\
$\circ$ Learned adjacency + Dijkstra~\cite{glane3d}, joint (optimum $t_a$ 0.35, point 0.3, lane score 0.5) & 64.22 & 59.22 & 71.10 & 58.55 & .201 \\
$\circ$ Learned adjacency + Dijkstra, frozen dense baseline (8 epochs) & 64.01 & -- & 71.31 & 58.07 & .200 \\
$\circ$ G2L grouping head, frozen dense baseline (8 epochs) & 66.14 & -- & 72.09 & 61.10 & .210 \\
\textbf{G2L} (Eq.~(4)) & \textbf{67.47} & \textbf{60.74} & 71.11 & 64.17 & .222 \\
\multicolumn{6}{@{}l}{\emph{BEV-LaneDet dense head (R34, our training setting)}} \\
$\circ$ Embedding clustering (trained for clustering) & 62.33 & -- & 65.22 & 59.68 & .251 \\
$\circ$ G2L grouping head & \textbf{63.73} & -- & 70.29 & 58.28 & .232 \\
G2L checkpoint decoded by clustering & 62.36 & -- & 65.24 & 59.72 & -- \\
\bottomrule
\end{tabularx}
\end{table*}

\para{Hand-designed schemes and threshold sensitivity.} \Cref{tab:s2b} lists all assembly schemes. Clustering and the two linkers share one point extraction: on each row, local maxima
above the score threshold are retained after an in-row NMS, each yielding a point $(X_r,\Yh_{rc},\hat Z_{rc})$.
\emph{Embedding clustering}~\cite{bevlanedet} visits points by descending score and merges each into the nearest
cluster centre in the embedding space if it is within the merge distance. Each cluster retains its best point per row,
and clusters of at least 4 rows are lanes. \emph{Greedy linking} goes from near to far, extrapolates each lane with
its last two points and attaches each point to the nearest lane within the gate. \emph{Hungarian linking} solves the
optimal assignment per row and lets a lane skip up to 2 rows. We tune the linkers on the grid threshold
$\{0.2,\dots,0.5\}$ \x\ gate $\{0.5,\dots,2\}$\,m and clustering on threshold $0.25$--$0.5$ \x\ merge distance
$1.5$--$3.5$ \x\ occupancy threshold. Sweeping the score threshold at the optimal merge distance
(3.5, G2L-S weights) yields:

\begin{center}\footnotesize
\begin{tabular}{@{}lcccccc@{}}
\toprule
Score threshold & 0.25 & 0.3 & 0.35 & 0.4 & 0.45 & \textbf{G2L} \\
\midrule
Precision & 53.5 & 58.4 & 63.1 & 67.7 & 71.8 & 71.1 \\
Recall & 73.7 & 71.0 & 67.9 & 63.9 & 59.3 & 64.2 \\
F1 & 62.0 & 64.1 & 65.4 & 65.7 & 64.9 & \textbf{67.5} \\
\bottomrule
\end{tabular}
\end{center}

Linear interpolation of this sweep yields a precision of 67.4 for clustering at the recall of G2L (64.2) and a recall of about 60 at its precision (71.1), which correspond to the 3.7 and 4.1 points of Sec.~4.3. The same optima hold on the dense baseline (clustering peak 65.5 at threshold 0.4, and 65.6 with merge distance 3.5). For G2L, $(\theta_e,\theta_m){=}(0.4,0.8)$ is fixed without per-model tuning, and each setting on the grid $\theta_e\in[0.2,0.7]\times\theta_m\in[0.5,0.9]$ exceeds the 65.7 peak of validation-tuned clustering, reaching 67.8 at the best setting. G2L recalls 70.6\,\% of the lanes at a precision of 64.0 when $\theta_e{=}\theta_m{=}0.2$, whereas default clustering has a precision of 58.2 at a recall of 70.9\,\%. In the frozen control, the clustering curve of the dense baseline has a precision of 69.7 at the recall of the G2L head (61.1), compared with 72.1 for G2L (\cref{tab:s2b}).

\para{Learned adjacency~\cite{glane3d}.} On the dense baseline, the 1024 highest-scoring cells are encoded by a 6-layer keypoint
transformer and reduced by PointNMS (1.0\,m) to 512 keypoints (256 to 384 in GLane3D). The directed adjacency between keypoints is trained
with a focal loss~\cite{focalloss}, with positive edges joining consecutive keypoints of one lane, and Dijkstra extracts a path from each start point to each end point. Position, height and category come from the dense head. The branch is
trained jointly for 16 epochs with the grouping-head schedule, or alone for 8 epochs on the frozen dense baseline, as is the G2L head of the frozen control. Following our GLane3D reproduction (Supp.~D), decoding also removes duplicate paths and filters lanes by a 0.5 score threshold ($+0.1$ and $+0.5$ F1 on the jointly trained model, reaching 64.22 F1 in \cref{tab:s2b}).

%% file: supp/n08_ablation.tex
\section{Geometry source and design ablation\texorpdfstring{~(Sec.~4.4)}{ (Sec. 4.4)}}
\label{supp:ablation}

\begin{table*}[tbp]
\centering\footnotesize
\setlength{\tabcolsep}{4pt}
\caption{\textbf{Design ablation} (full version of Tab.~4 of the paper; bold: G2L-S). ``Slope'': F1 on frames whose
uphill or downhill slope (Huber line fit of the ground-truth height against forward distance) is at least 2\,\%,
10\,\% of the frames. ``3 runs'': mean\,$\pm$\,std; the other columns are seed 0.}
\label{tab:s2a}
\begin{tabularx}{\linewidth}{@{}>{\raggedright\arraybackslash}Xccccccccc@{}}
\toprule
Setting & F1 & $\Delta$F1 & P & R & Cat.\,Acc & x near / far & z near / far & Slope & 3 runs \\
\midrule
\multicolumn{10}{@{}l}{\emph{Cumulative ($\Delta$F1 relative to the previous row)}} \\
(a) Dense head + clustering, flat-ground IPM, no geom.\ aug. & 63.10 & -- & 61.68 & 64.58 & 88.63 & .219 / .250 & .077 / .110 & -- & -- \\
(b) + geometric augmentation and GridMask & 63.55 & +0.45 & 58.45 & 69.64 & 89.15 & .197 / .243 & .069 / .102 & -- & -- \\
(c) + RPP (with in-layer refit) $=$ dense baseline & 64.11 & +0.56 & 58.75 & 70.53 & 89.67 & .207 / .237 & .069 / .101 & -- & 63.90\,$\pm$\,0.19 \\
(d) + grouping head (column-centre hard mask, per token) & 66.04 & +1.93 & 66.01 & 66.08 & 92.56 & .230 / .291 & .070 / .100 & 46.2 & -- \\
(e) + graded target by predicted position & 66.62 & +0.58 & 67.38 & 65.88 & 93.25 & .204 / .240 & .070 / .100 & 48.6 & -- \\
(f$'$) + per-cell membership & 66.79 & +0.17 & 71.22 & 62.89 & 92.63 & .198 / .228 & .070 / .098 & 47.7 & 66.91\,$\pm$\,0.19 \\
(f) + nearest-lane exclusivity in training $=$ \textbf{G2L-S} & \textbf{67.47} & +0.68 & 71.11 & 64.17 & 92.66 & .190 / .222 & .069 / .099 & \textbf{50.2} & 67.36\,$\pm$\,0.13 \\
\multicolumn{10}{@{}l}{\emph{Single changes ($\Delta$F1 relative to G2L-S)}} \\
Membership decided by the column centre & 66.90 & $-$0.57 & 71.11 & 63.16 & 92.94 & .191 / .219 & .068 / .098 & 49.0 & 67.30\,$\pm$\,0.40 \\
Hard 0/1 membership target & 67.41 & $-$0.06 & 69.65 & 65.32 & 93.07 & .202 / .235 & .072 / .102 & 50.0 & -- \\
Flat-ground IPM & 66.96 & $-$0.51 & 71.57 & 62.91 & 92.46 & .192 / .234 & .070 / .101 & 47.0 & 66.94\,$\pm$\,0.14 \\
\multicolumn{10}{@{}l}{\emph{Queries also regress the lane; one network, three read-outs ($\Delta$F1 relative to G2L-S)}} \\
Geometry from the dense head & 67.33 & $-$0.14 & 70.94 & 64.08 & 92.67 & .202 / .224 & .071 / .101 & -- & -- \\
Geometry from the query & 67.50 & +0.03 & 71.00 & 64.33 & 92.59 & .214 / .222 & .076 / .103 & -- & -- \\
Geometry and extent from the query & 67.17 & $-$0.30 & 69.92 & 64.62 & 92.63 & .215 / .229 & .076 / .104 & -- & -- \\
\multicolumn{10}{@{}l}{\emph{Input and backbone ($\Delta$F1 relative to G2L-S)}} \\
Input 360\x480 & 64.72 & $-$2.75 & 69.65 & 60.45 & 91.36 & .211 / .238 & .074 / .106 & -- & -- \\
Input 360\x480, dense baseline & 61.83 & $-$5.64 & 57.20 & 67.29 & 87.93 & .211 / .251 & .072 / .105 & -- & -- \\
G2L-B (R50) & 68.33 & +0.86 & 71.20 & 65.68 & 93.48 & .195 / .216 & .066 / .095 & -- & -- \\
\bottomrule
\end{tabularx}
\end{table*}

\begin{figure*}[tbp]
\centering
\includegraphics[width=\linewidth]{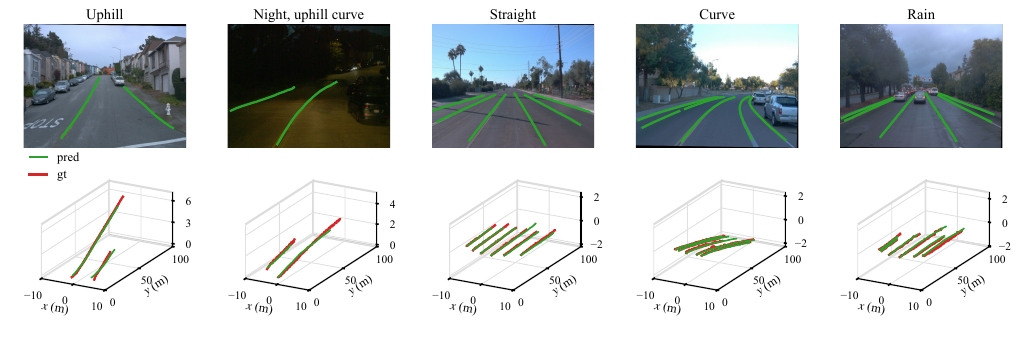}
\caption{\textbf{G2L-S lanes in 3D} (OpenLane val). Top: the input with the predicted lanes projected. Bottom: the
predicted lanes (green) over the ground truth (red) within the $\pm$10\,m of the official evaluation; $x$ lateral, $y$ forward, $z$ up, in
metres.}
\label{fig:s3d}
\end{figure*}

\para{Cumulative design chain (\cref{tab:s2a}).} Starting from the flat-ground dense head~(a, 63.10 F1), geometric augmentation with GridMask~(b) and RPP~(c) improve the dense baseline to 64.11 F1. Adding a basic token-level grouping head with a column-centre hard mask~(d) improves F1 to 66.04 ($+1.93$). However, lateral error increases ($x$ near/far from .207/.237 to .230/.291), since a $3\times2$ patch (spanning up to 6\,m in the far range) assigns one membership to all six cells, including off-lane cells of a member patch in the per-row average. Introducing the graded predicted-position target~(e), per-cell membership~(f$'$) and nearest-lane exclusivity~(f) reduces lateral and height errors to .190/.222 and .069/.099, and improves Slope F1 from 46.2 to 50.2 and overall F1 by a further 1.43 (to 67.47).

\para{Single changes and input variants.} In the second block of \cref{tab:s2a}, replacing the graded target of Eq.~(3) with a hard 0/1 target shifts the precision--recall balance (69.65 / 65.32 vs.\ 71.11 / 64.17) and increases both lateral ($x$ .202/.235) and height ($z$ .072/.102) errors. Replacing RPP with flat-ground IPM reduces Slope F1 by 3.2 (47.0 vs.\ 50.2). Defining Eq.~(3) from the predicted lateral position rather than the column centre aligns the training target with the weighted-average read-out of Eq.~(4), which increases Slope F1 from 49.0 to 50.2 (seed-0 overall 67.47 vs.\ 66.90) and cuts the 3-run standard deviation from 0.40 to 0.13 (67.36\,$\pm$\,0.13 vs.\ 67.30\,$\pm$\,0.40). At $360\times480$ input (fourth block), the grouping head improves F1 by 2.9 (61.83 to 64.72) and increases precision from 57.20 to 69.65, consistent with $600\times800$ and BEV-LaneDet (Tab.~3). Decoded by clustering, the G2L network remains within 0.2 F1 of the dense baseline trained for clustering (61.8 vs.\ 61.8 at $360\times480$, 63.9 vs.\ 64.1 at $600\times800$, and 62.4 vs.\ 62.3 on BEV-LaneDet).

\para{Geometry source and 3D visualisation.} The three rows in the third block of \cref{tab:s2a} correspond to the query-regression variant of Sec.~4.4. Decoding the same weights in three ways compares dense-head geometry with query-regressed polynomial shape (.202/.224 vs.\ .214/.222 in $x$ and .071/.101 vs.\ .076/.103 in $z$) and compares membership extent with polynomial start/end regression (71.00 vs.\ 69.92 precision and .222 vs.\ .229 $x$ far). \Cref{fig:s3d} visualises G2L-S predictions in both image projection and 3D BEV across uphill, night-curve, straight, curved and rainy scenes.

%% file: supp/n10_deploy.tex
\section{Efficiency and deployment\texorpdfstring{~(Sec.~4.5)}{ (Sec. 4.5)}}
\label{supp:deploy}

\begin{table*}[tbp]
\centering\footnotesize
\setlength{\tabcolsep}{3.1pt}
\renewcommand{\arraystretch}{1.45}
\caption{\textbf{Full version of Tab.~5 of the paper} (14 models; Jetson Orin Nano Super 8\,GB, MAXN\_SUPER).
``Inference'': TensorRT execution (for G2L including in-graph decoding); ``post-proc.'': host time from network
outputs to lanes. Increase: median latency with the most predicted lanes minus that with none (G2L-S: 12 lanes, 12.30 vs.
11.96\,ms). $*$: GPU post-processing in the official code; $\dagger$: our reproduced weights; $\diamond$: partly in fp32 (see text). F1: G2L, the dense
baseline and $\dagger$ on the full validation set, compared methods from their papers (PersFormer: the v1.2 result of its official repository). Bold: best Total latency, Increase and F1.}
\label{tab:s9b}
\begin{tabularx}{\linewidth}{@{}lllcc>{\raggedright\arraybackslash}Xccccc@{}}
\toprule
Method & Backbone & Input & \shortstack{Params\\(M)} & \shortstack{MACs\\(G)} & Post-processing & \shortstack{Inference\\p50 (ms)} & \shortstack{Post-proc.\\p50 / p99 (ms)} & \shortstack{Total\\p50 / p99 (ms)} & \shortstack{Increase with\\more lanes (ms)} & F1 \\
\midrule
\textbf{G2L-S} & R18 & 600\x800 & 22.2 & 32.1 & fixed thresholds + weighted average \mbox{(in graph)} & 11.9 & 0.2 / 0.4 & \textbf{12.1} / \textbf{12.3} & \textbf{+0.3} & 67.5 \\
Anchor3DLane~\cite{anchor3dlane} & R18 & 360\x480 & 12.2 & 38.0 & NMS$*$ & 9.9 & 2.2 / 3.5 & \textbf{12.1} / 13.4 & +1.7 & 53.1 \\
Anchor3DLane++~\cite{anchor3dlanepp} & R18 & 360\x480 & 217.4 & 40.3 & NMS$*$ & 13.4 & 0.6 / 1.6 & 14.0 / 14.9 & +1.1 & 57.9 \\
\emph{Dense baseline} & R18 & 600\x800 & 21.2 & 31.3 & clustering & 10.4 & 11.2 / 19.8 & 21.6 / 30.2 & +10.0 & 64.1 \\
BEV-LaneDet~\cite{bevlanedet}$\dagger$ & R34 & 576\x1024 & 43.2 & 54.6 & clustering & 13.0 & 12.3 / 66.9 & 25.5 / 80.0 & +52.6 & 62.1 \\
\textbf{G2L-B} & R50 & 600\x800 & 46.9 & 80.9 & as G2L-S & 25.3 & 0.2 / 0.4 & 25.6 / 26.6 & +0.5 & \textbf{68.3} \\
LATR-Lite~\cite{latr}$\diamond$ & R50 & 720\x960 & 41.5 & 115.8 & score threshold$*$ & 46.7 & 0.4 / 0.7 & 47.1 / 47.8 & +0.5 & 61.5 \\
Anchor3DLane++~\cite{anchor3dlanepp} & R50 & 360\x480 & 230.8 & 75.6 & NMS$*$ & 47.6 & 0.7 / 1.5 & 48.4 / 49.6 & +1.5 & 59.4 \\
LATR~\cite{latr}$\diamond$ & R50 & 720\x960 & 48.2 & 144.2 & score threshold$*$ & 61.8 & 0.4 / 0.7 & 62.2 / 62.8 & +0.4 & 61.9 \\
PersFormer~\cite{persformer} & EffNet-B7 & 360\x480 & 61.6 & 92.2 & NMS$*$ & 74.0 & 7.9 / 10.0 & 82.0 / 84.3 & +3.6 & 53.1 \\
HSDF-Lane + FPN~\cite{hsdflane}$\diamond$ & R50 & 600\x800 & 35.2 & 113.1 & clustering & 90.9 & 39.4 / 120.4 & 130.1 / 211.3 & +69.0 & 66.9 \\
Anchor3DLane++~\cite{anchor3dlanepp} & R50 & 720\x960 & 236.7 & 289.8 & NMS$*$ & 165.3 & 0.7 / 1.5 & 166.1 / 168.2 & +1.5 & 62.4 \\
SC-Lane~\cite{sclane} & R50 & 600\x800 & 90.0 & 329.1 & clustering & 153.1 & 37.7 / 111.0 & 190.7 / 264.3 & +84.9 & 64.3 \\
HSDF-Lane~\cite{hsdflane} & R50 & 600\x800 & 39.8 & 238.3 & clustering & 157.4 & 39.1 / 108.7 & 196.5 / 266.2 & +82.8 & 66.3 \\
\bottomrule
\end{tabularx}
\end{table*}

\para{Latency protocol (\cref{tab:s9b}).} G2L runs on JetPack 7.2.1 / TensorRT 10.16 with locked clocks as one fp16 engine that
includes lane decoding (coordinate geometry and decoding in fp32). On the full validation set, the G2L-S engine reproduces the PyTorch F1 (67.47), and G2L-B is exported and built identically. Medians are over
100 frames \x\ 10 rounds, excluding pre-processing (1.25\,ms for G2L, on the GPU).

\para{Compared methods.} GLane3D, ReManNet and SGC-Lane have no released weights and are not timed. We export the others from their official OpenLane weights (our reproduction for BEV-LaneDet) with static batch 1.
Multi-scale deformable attention and deformable convolutions use native TensorRT plugins where supported (PersFormer, HSDF-Lane, SC-Lane and ResNet-50 Anchor3DLane++) and equivalent standard operators otherwise, matching the official outputs frame by frame. We build all
engines with the same script, in fp16 except for part of the LATR decoder and four scalar nodes of the HSDF-Lane + FPN
camera projection, whose intermediate values exceed the fp16 range. We port the pre- and post-processing of the compared methods from
the official validation code to the Orin CPU, with the NMS of PersFormer vectorised (outputs identical to its CUDA kernel). Post-processing that the official code runs on the GPU (score threshold of LATR and LATR-Lite, NMS of Anchor3DLane, Anchor3DLane++ and
PersFormer) is marked~$*$. We count MACs on the same ONNX exports (deformable convolutions as expanded convolutions,
sampling excluded). On 100 validation frames, the fp16 engines of the compared models remain within 0.31 F1 of their onnxruntime fp32 results.

\begin{figure*}[tbp]
\centering
\begin{subfigure}[t]{0.492\linewidth}
\centering
\includegraphics[width=\linewidth]{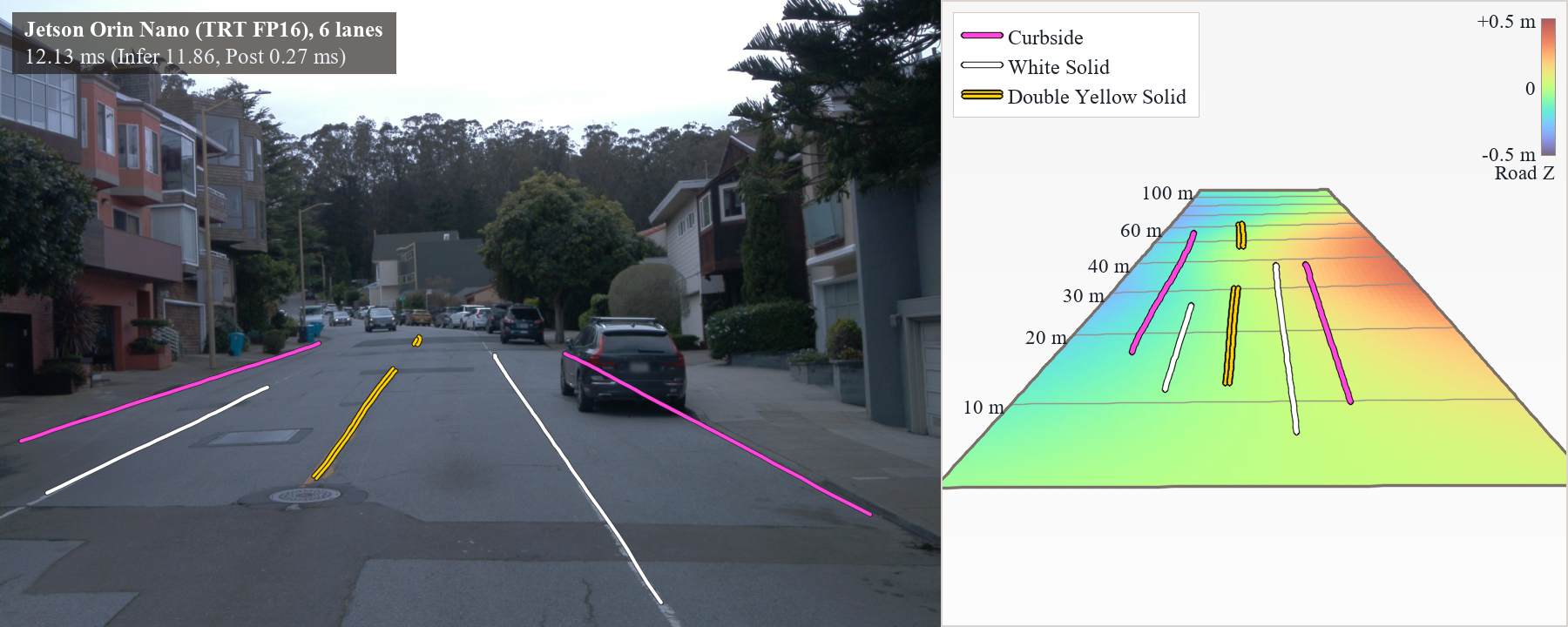}
\caption*{6 lanes, 12.13\,ms}
\end{subfigure}\hfill
\begin{subfigure}[t]{0.492\linewidth}
\centering
\includegraphics[width=\linewidth]{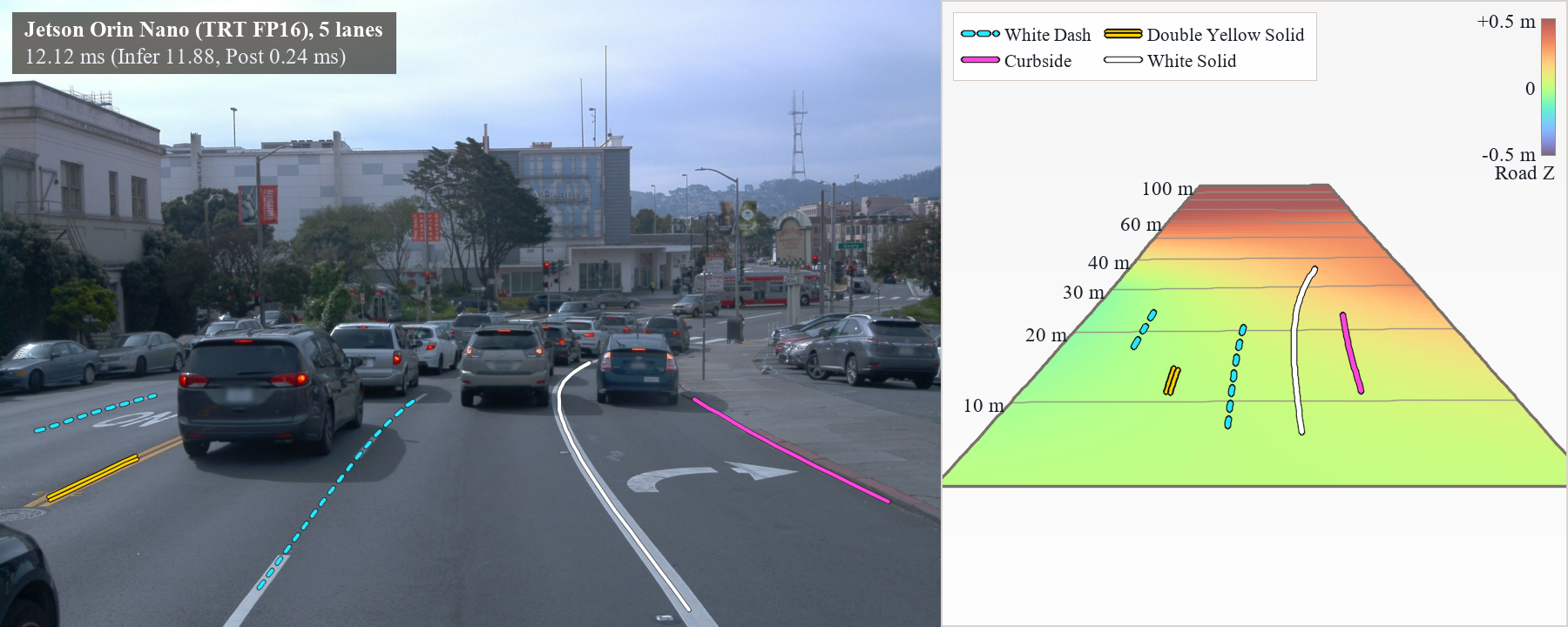}
\caption*{5 lanes, 12.12\,ms}
\end{subfigure}
\caption{\textbf{On-device G2L-S visualisation: up \& down} (ResNet-18, 600\x800, Jetson Orin Nano Super, TensorRT fp16). Top-left: per-frame median latency over 10 rounds (inference and post-processing; excluding 1.25\,ms GPU pre-processing). Left: 2D projection; right: 1:1 3D road surface (Road~$Z$ $\pm 0.5$\,m) and predicted lanes by category.}
\label{fig:jetson_updown}
\end{figure*}

\begin{figure*}[tbp]
\centering
\begin{subfigure}[t]{0.492\linewidth}
\centering
\includegraphics[width=\linewidth]{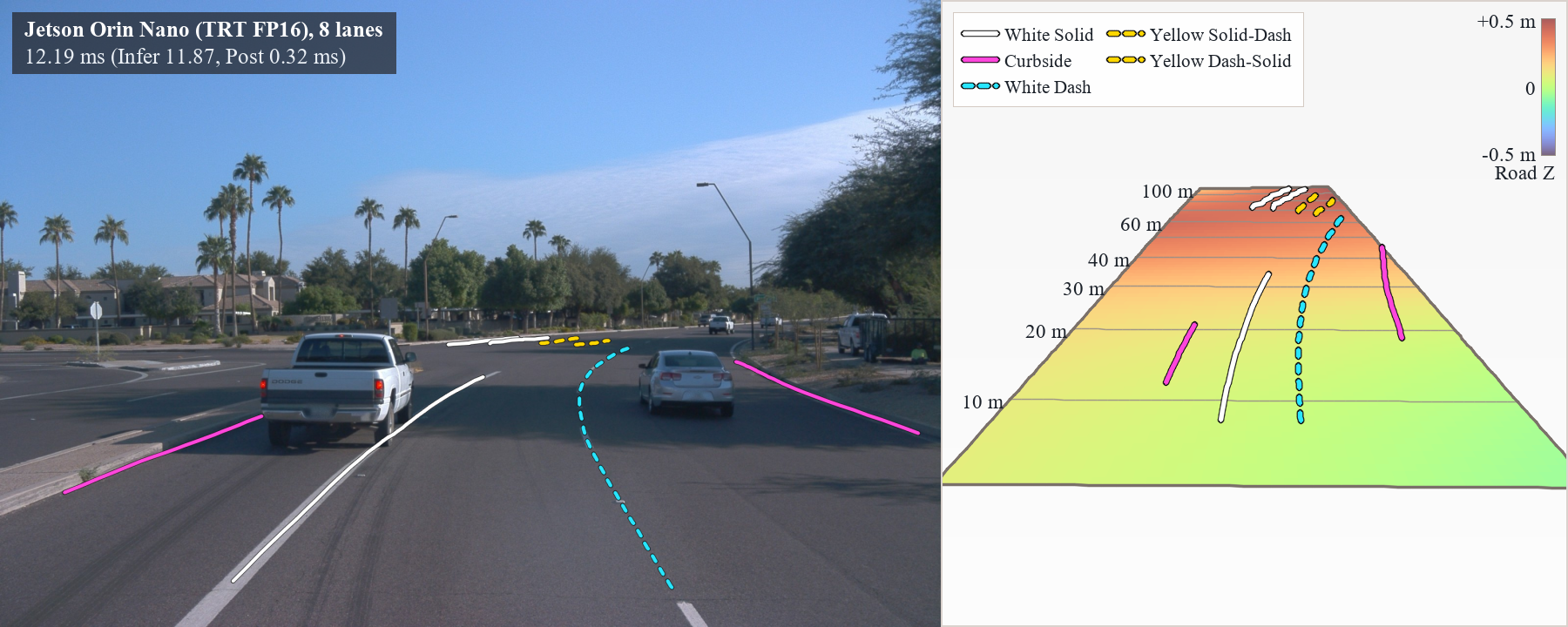}
\caption*{8 lanes, 12.19\,ms}
\end{subfigure}\hfill
\begin{subfigure}[t]{0.492\linewidth}
\centering
\includegraphics[width=\linewidth]{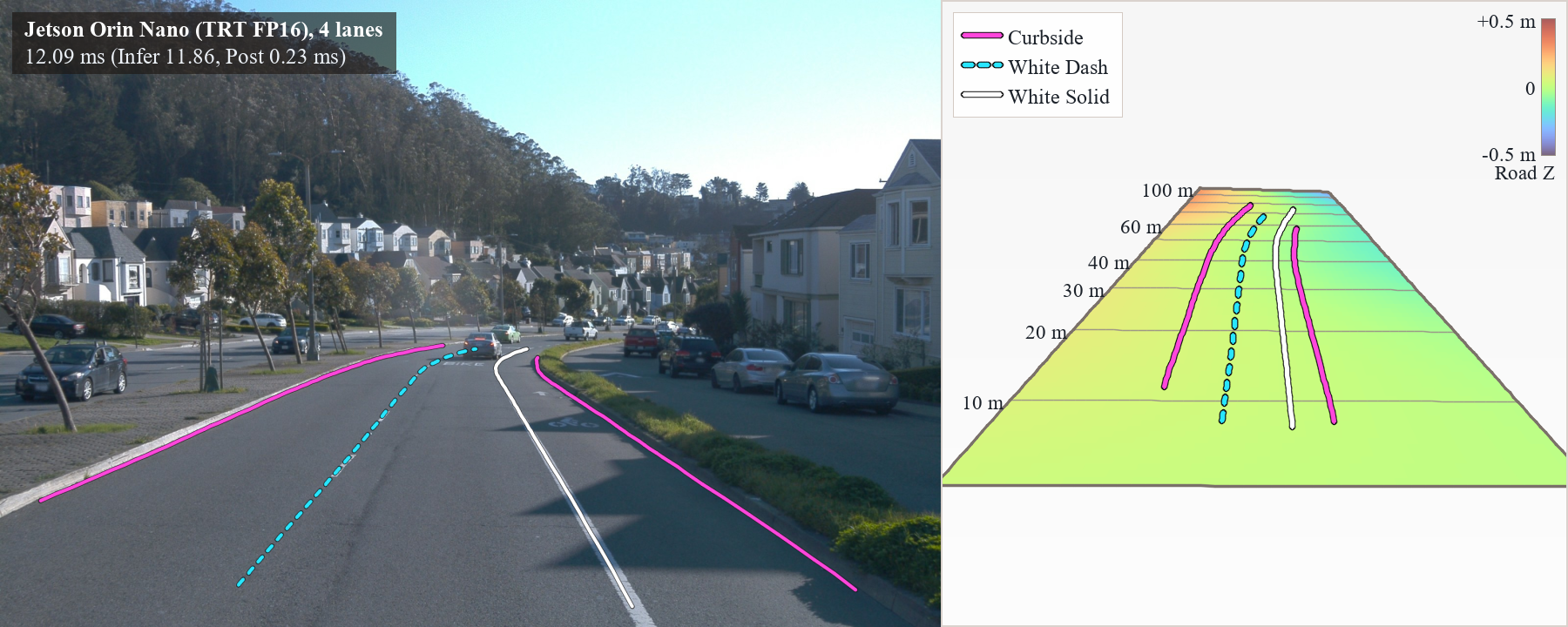}
\caption*{4 lanes, 12.09\,ms}
\end{subfigure}
\caption{\textbf{On-device G2L-S visualisation: curve.} Same device, model, timing protocol and view layout as \cref{fig:jetson_updown}.}
\label{fig:jetson_curve}
\end{figure*}

\begin{figure*}[tbp]
\centering
\begin{subfigure}[t]{0.492\linewidth}
\centering
\includegraphics[width=\linewidth]{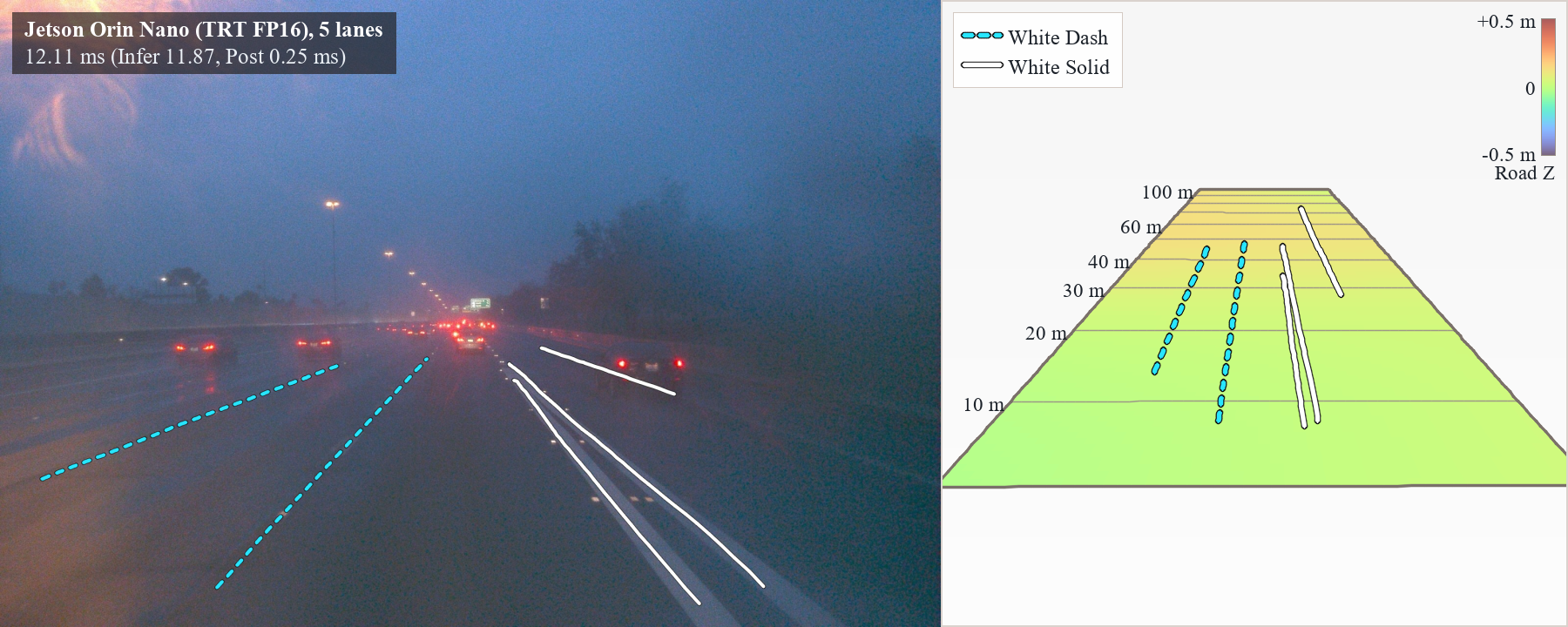}
\caption*{5 lanes, 12.11\,ms}
\end{subfigure}\hfill
\begin{subfigure}[t]{0.492\linewidth}
\centering
\includegraphics[width=\linewidth]{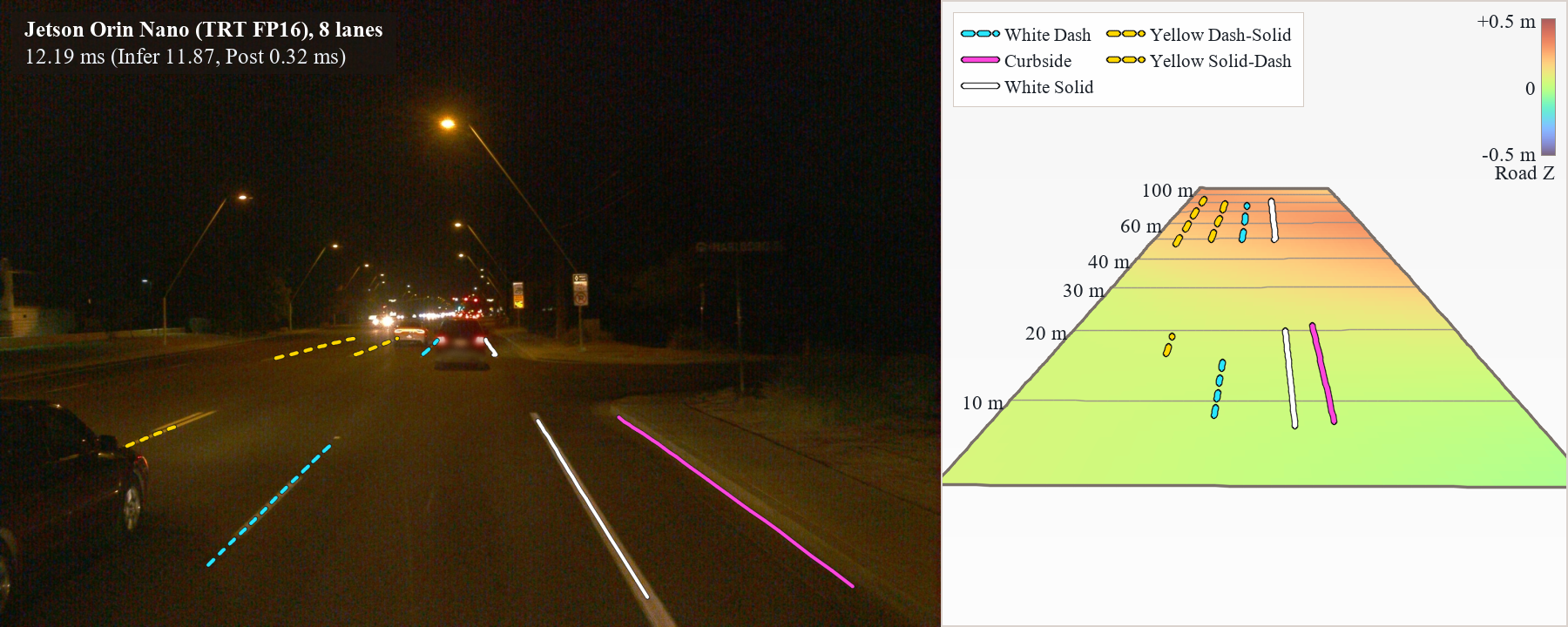}
\caption*{8 lanes, 12.19\,ms}
\end{subfigure}
\caption{\textbf{On-device G2L-S visualisation: night.} Same device, model, timing protocol and view layout as \cref{fig:jetson_updown}.}
\label{fig:jetson_night}
\end{figure*}

\begin{figure*}[tbp]
\centering
\begin{subfigure}[t]{0.492\linewidth}
\centering
\includegraphics[width=\linewidth]{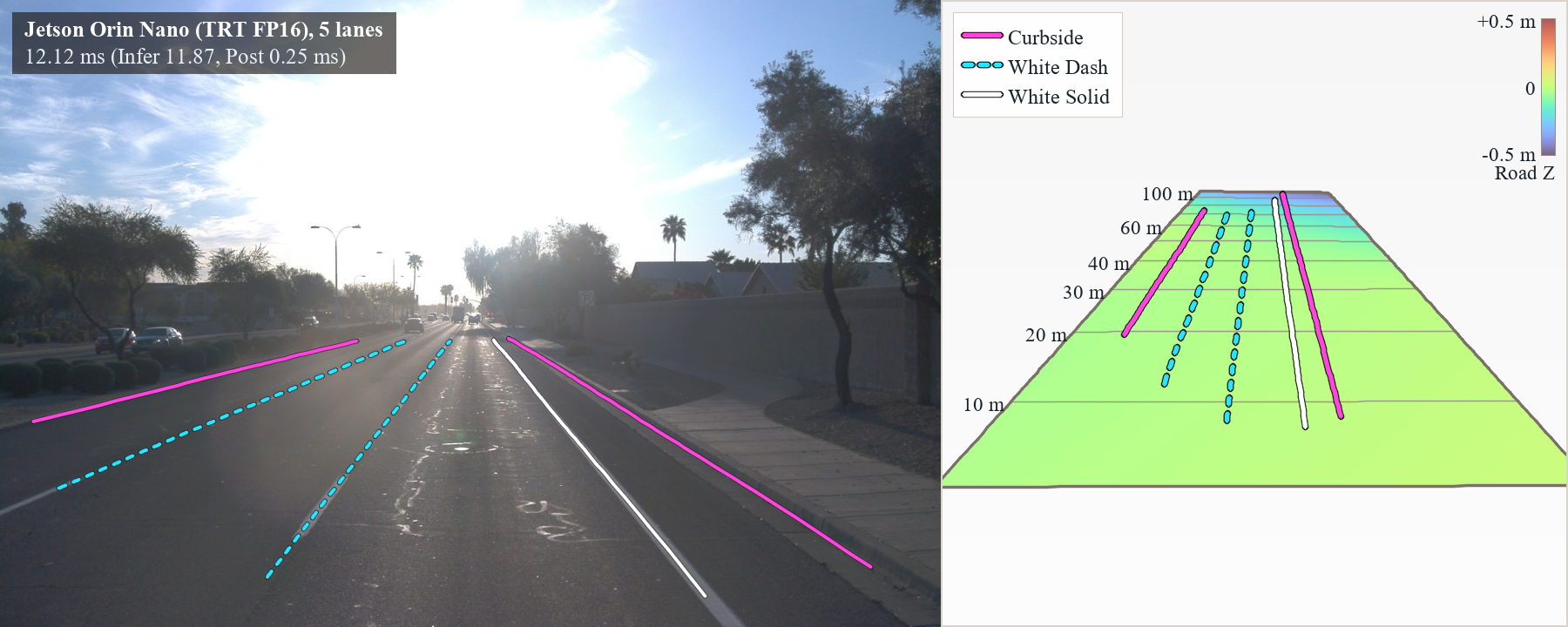}
\caption*{Backlight, 5 lanes, 12.12\,ms}
\end{subfigure}\hfill
\begin{subfigure}[t]{0.492\linewidth}
\centering
\includegraphics[width=\linewidth]{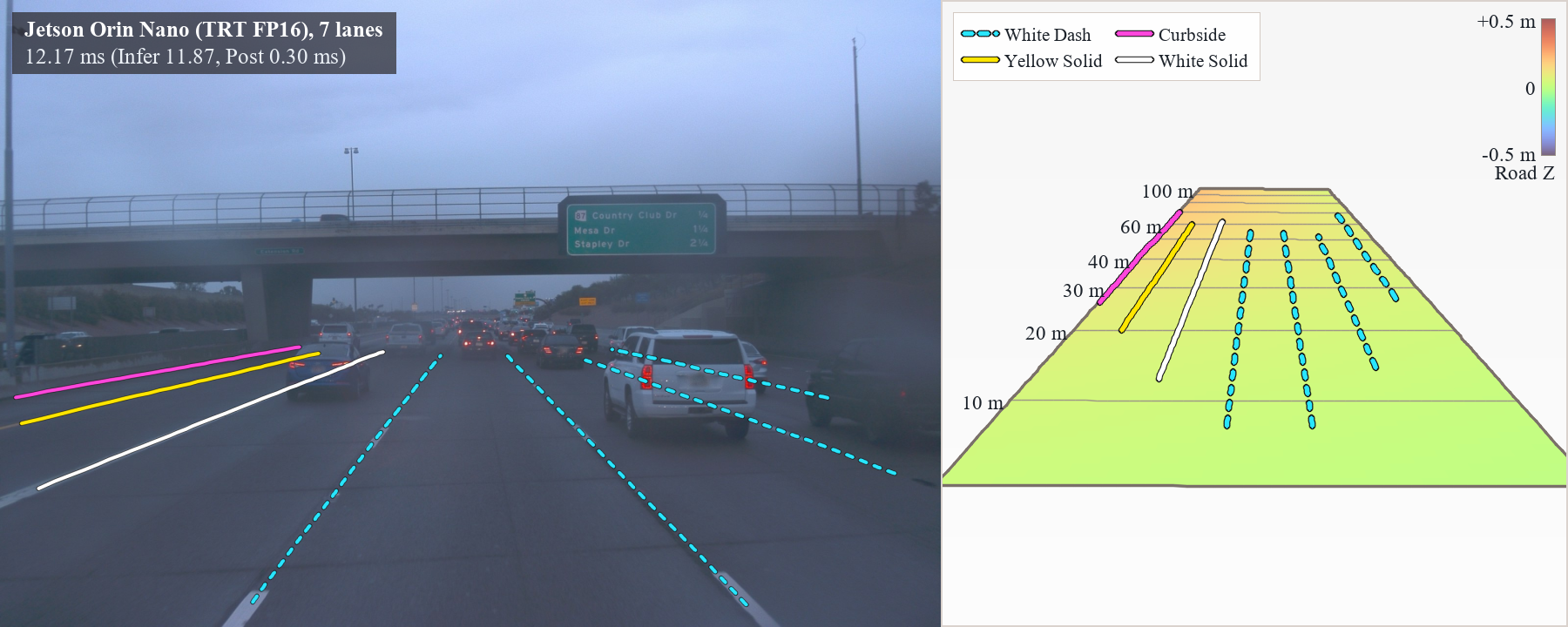}
\caption*{Rain, 7 lanes, 12.17\,ms}
\end{subfigure}
\caption{\textbf{On-device G2L-S visualisation: extreme weather.} Same device, model, timing protocol and view layout as \cref{fig:jetson_updown}.}
\label{fig:jetson_weather}
\end{figure*}

\begin{figure*}[tbp]
\centering
\begin{subfigure}[t]{0.492\linewidth}
\centering
\includegraphics[width=\linewidth]{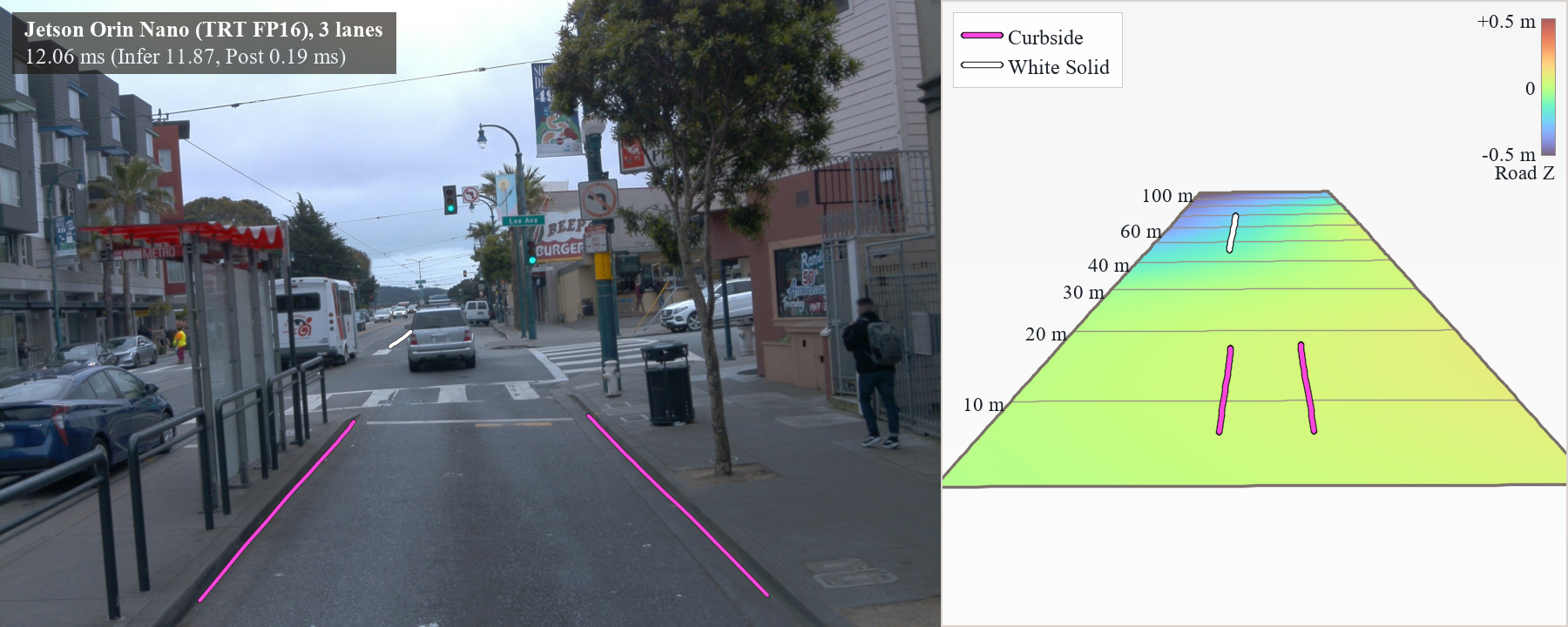}
\caption*{3 lanes, 12.06\,ms}
\end{subfigure}\hfill
\begin{subfigure}[t]{0.492\linewidth}
\centering
\includegraphics[width=\linewidth]{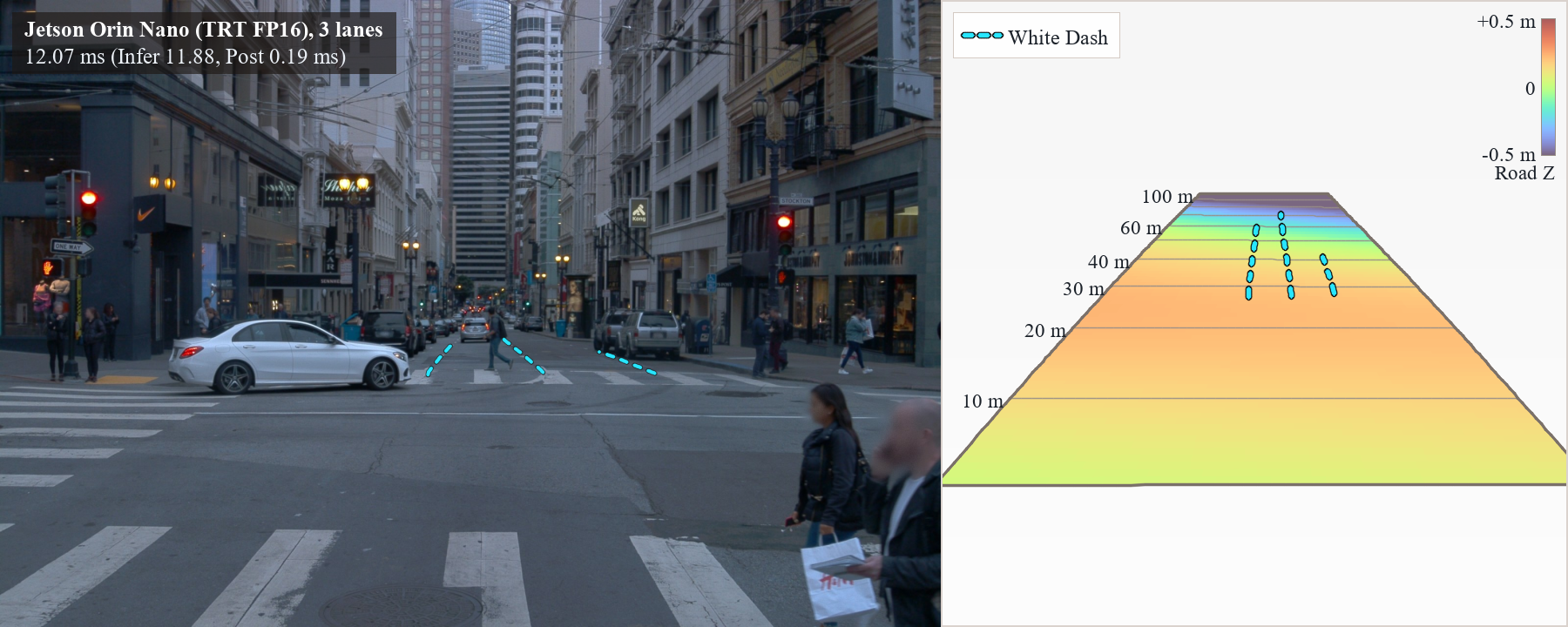}
\caption*{3 lanes, 12.07\,ms}
\end{subfigure}
\caption{\textbf{On-device G2L-S visualisation: intersection.} Same device, model, timing protocol and view layout as \cref{fig:jetson_updown}.}
\label{fig:jetson_inter}
\end{figure*}

\begin{figure*}[tbp]
\centering
\begin{subfigure}[t]{0.492\linewidth}
\centering
\includegraphics[width=\linewidth]{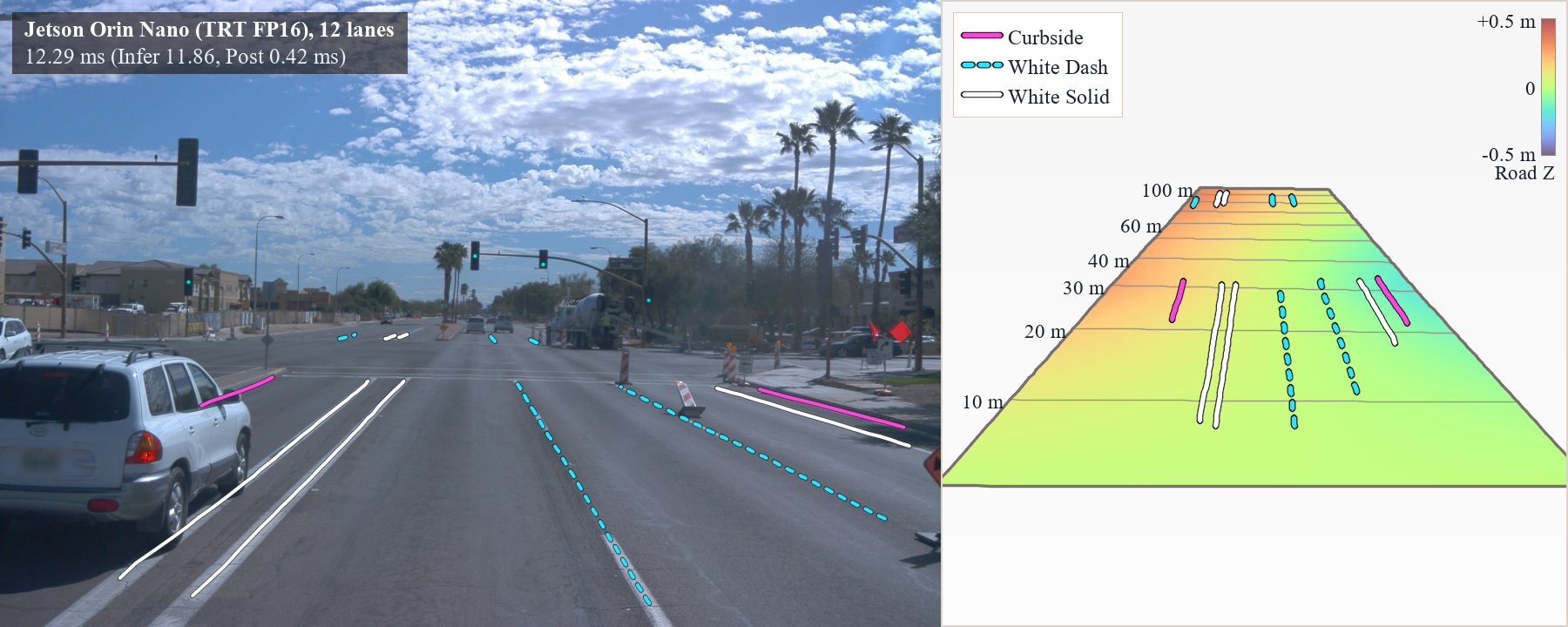}
\caption*{12 lanes, 12.29\,ms}
\end{subfigure}\hfill
\begin{subfigure}[t]{0.492\linewidth}
\centering
\includegraphics[width=\linewidth]{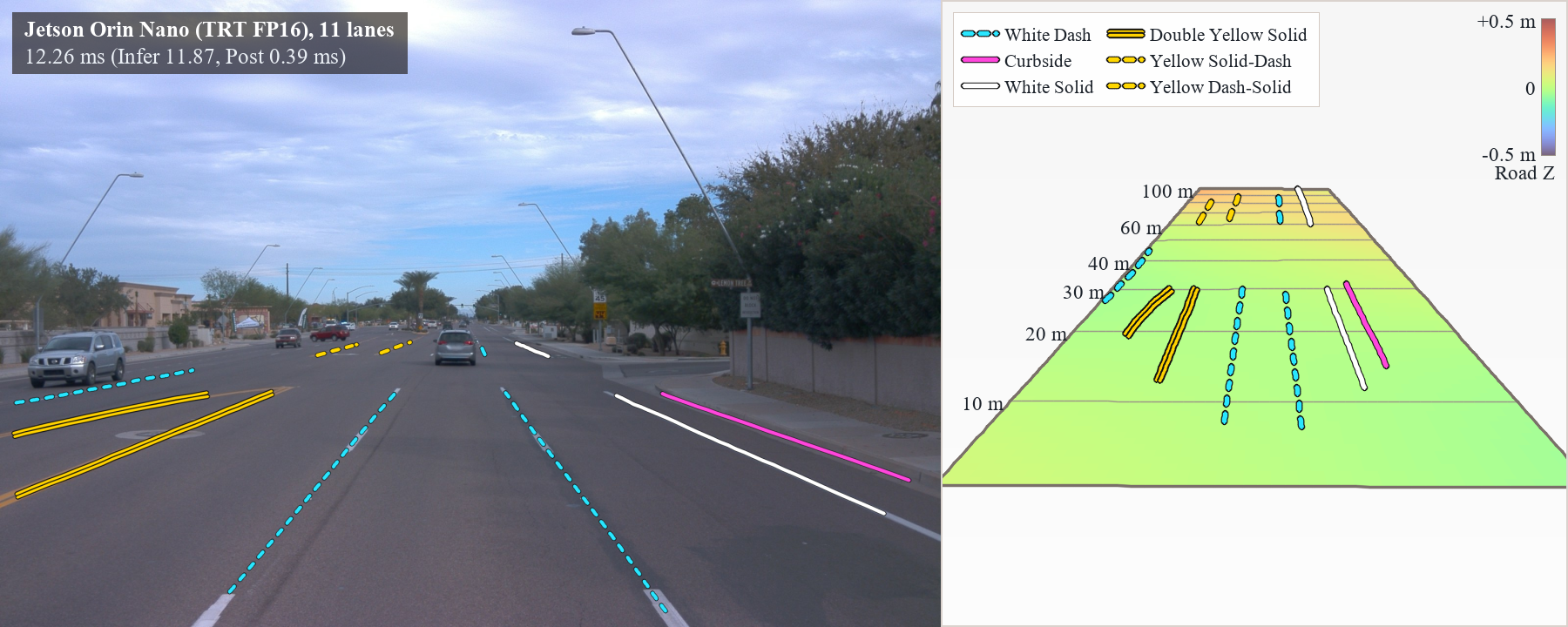}
\caption*{11 lanes, 12.26\,ms}
\end{subfigure}
\caption{\textbf{On-device G2L-S visualisation: merge \& split.} Same device, model, timing protocol and view layout as \cref{fig:jetson_updown}.}
\label{fig:jetson_merge}
\end{figure*}

\para{Deterministic runtime across driving scenarios.} For onboard perception, worst-case frame latency matters alongside median latency on sparse roads. Because clustering post-processing scales with the number of active cells and lanes, its runtime grows on multi-lane roads such as merge-and-split zones (11--12 lanes in \cref{fig:jetson_merge}). On our ResNet-18 dense baseline, moving from empty to crowded frames increases median latency by 10.0\,ms and increases p99 latency to 30.2\,ms, while the compared clustering detectors reach 80.0--266.2\,ms at p99 (\cref{tab:s9b}). Since G2L decodes lanes inside one fixed-shape TensorRT graph without data-dependent branching or host search, its latency on the Orin Nano Super varies by 0.3\,ms from 0 to 12 lanes (11.96 to 12.30\,ms, p99 12.3\,ms; 25.6 / 26.6\,ms and $+0.5$\,ms for G2L-B). Within the 12--14\,ms latency bracket, G2L-S achieves 9.6 to 14.4 higher F1 than the $360\times480$ anchor models. On the full validation set, the G2L-S fp16 engine matches PyTorch fp32 within 0.03 F1 in each of the six scenarios, including night, extreme weather and slopes. \Cref{fig:jetson_updown,fig:jetson_curve,fig:jetson_night,fig:jetson_weather,fig:jetson_inter,fig:jetson_merge} show on-device predictions, reconstructed RPP road surfaces and per-frame latencies (12.06 to 12.29\,ms across 3 to 12 lanes) across all six OpenLane scenarios.

\begin{table*}[tbp]
\centering\footnotesize
\renewcommand{\arraystretch}{1.05}
\caption{\textbf{Apollo 3D Synthetic, in-domain.} F and the errors are taken at the lane score threshold that
maximises F, and AP over 19 thresholds is also reported; bold marks the best value per column. Rare Subset is
evaluated with the Balanced weights; numbers of BEV-LaneDet are from its CVPR version, those of LaneCPP from the
GLane3D supplementary material.}
\label{tab:s10}
\begin{tabular*}{\linewidth}{@{\extracolsep{\fill}}llccccc@{}}
\toprule
Method & Backbone & Balanced F / AP & Rare F / AP & Visual F / AP & Balanced x near / far & Balanced z near / far \\
\midrule
Anchor3DLane~\cite{anchor3dlane} & R18 & 95.6 / 97.2 & 94.4 / 96.9 & 91.4 / 93.6 & .052 / .306 & .015 / .223 \\
LATR~\cite{latr} & R50 & 96.8 / 97.9 & 96.1 / 97.3 & 95.1 / 96.6 & .022 / .253 & \textbf{.007} / \textbf{.202} \\
LaneCPP~\cite{lanecpp} & EffNet & 97.4 / \textbf{99.5} & 96.2 / 98.6 & 90.4 / 93.7 & .030 / .277 & .011 / .206 \\
DynaPlane-Lane~\cite{dynaplane} & R50 & 97.0 / -- & 96.7 / -- & 95.8 / -- & -- & -- \\
BEV-LaneDet~\cite{bevlanedet} & R34 & 96.9 / -- & 97.6 / -- & 95.0 / -- & \textbf{.016} / .242 & .020 / .216 \\
GLane3D~\cite{glane3d} & R50 & \textbf{98.1} / 98.8 & \textbf{98.4} / 99.1 & 92.7 / 94.8 & .021 / .250 & \textbf{.007} / .213 \\
ReManNet~\cite{remannet} & R18 & 96.9 / -- & 97.1 / -- & 96.8 / -- & .033 / .259 & .014 / .213 \\
ReManNet~\cite{remannet} & R50 & 96.9 / -- & 97.2 / -- & \textbf{96.9} / -- & .035 / \textbf{.228} & .020 / .205 \\
\textbf{G2L-S} & R18 & 97.8 / 99.3 & 97.8 / \textbf{99.9} & 96.6 / \textbf{98.8} & .023 / .267 & .012 / .217 \\
\textbf{G2L-B} & R50 & 97.8 / 99.1 & 98.2 / \textbf{99.9} & 96.1 / 98.6 & .024 / .265 & .013 / .218 \\
\bottomrule
\end{tabular*}
\end{table*}
\FloatBarrier

%% file: supp/n11_apollo.tex
\section{Apollo 3D Synthetic\texorpdfstring{~(Sec.~4.5)}{ (Sec. 4.5)}}
\label{supp:apollo}

\para{Setting.} We use the 7,498 released frames and the official splits of Gen-LaneNet~\cite{genlanenet}. We train separate models on Balanced (5,992 / 1,496 frames) and Visual Variations (3,968 / 472), and evaluate Rare Subset (320 test frames sharing the Balanced training split) with the Balanced weights. The input is 600\x800 with per-frame camera parameters. Training takes 100 epochs, and the EMA weights of the last epoch are reported. Our evaluator reproduces the released results of Gen-LaneNet and
3D-LaneNet~\cite{3dlanenet}. The zero-shot evaluation of Tab.~6 uses the OpenLane weights and images normalised to the OpenLane virtual camera.

\para{In-domain results (\cref{tab:s10}).} Under the official protocol, G2L-S (ResNet-18) reaches 97.8 F and 99.3 AP on Balanced, outperforming all ResNet-18/34 methods in F and exceeding the ResNet-50 LATR, DynaPlane-Lane and ReManNet. On Rare Subset, G2L-S and G2L-B reach 97.8 and 98.2 F and share the highest AP (99.9). On Visual Variations (illumination changes between training and testing), G2L-S and G2L-B achieve the highest AP (98.8 and 98.6, compared with 96.6 for LATR and 94.8 for GLane3D). With the fixed OpenLane thresholds $(\theta_e,\theta_m){=}(0.4,0.8)$ instead of a score-threshold sweep, F on the same checkpoints remains within 0.12 of \cref{tab:s10} across all six split--backbone pairs (97.77, 97.69 and 96.55 for G2L-S; 97.78, 98.18 and 96.07 for G2L-B).